%% file: main.tex
\pdfoutput=1
\documentclass{article}

\usepackage[preprint]{neurips_2026}

\usepackage[utf8]{inputenc}
\usepackage[T1]{fontenc}
\usepackage{amsmath,amssymb,amsthm}
\usepackage{mathtools}
\usepackage{bm}
\usepackage{booktabs}
\usepackage{array}
\usepackage{tabularx}
\usepackage{multirow}
\usepackage{graphicx}
\usepackage{nicefrac}
\usepackage{microtype}
\usepackage{xcolor}
\usepackage{enumitem}
\usepackage{placeins}
\usepackage{pifont}
\usepackage[colorlinks=true,citecolor=blue!55!black,linkcolor=blue!55!black,urlcolor=blue!55!black,pdftitle={FisherAcc: Minute-Scale Full-Parameter Empirical Fisher Eigenspaces for 550B LLMs},pdfauthor={Qihong Lin, Jiang Liu, Zhi Zhou, Huabing Yan}]{hyperref}
\usepackage{url}

\newtheorem{proposition}{Proposition}
\newtheorem{corollary}{Corollary}

\newcommand{\cmark}{\ding{51}}
\newcommand{\xmark}{\ding{55}}
\newcommand{\R}{\mathbb{R}}
\newcommand{\E}{\mathbb{E}}
\newcommand{\tr}{\operatorname{tr}}
\newcommand{\orth}{\operatorname{orth}}
\newcommand{\range}{\operatorname{range}}
\newcommand{\rank}{\operatorname{rank}}
\newcommand{\sign}{\operatorname{sign}}
\newcommand{\diag}{\operatorname{diag}}

\newcommand{\DLASFD}{\textsc{DL-ASFD}}
\newcommand{\AutoCheb}{\texttt{AutoCheb}}
\newcommand{\StratEdit}{StratEdit}

\setlist[itemize]{leftmargin=1.4em,itemsep=2pt,topsep=3pt}
\setlist[enumerate]{leftmargin=1.6em,itemsep=2pt,topsep=3pt}

\title{FisherAcc: Minute-Scale Full-Parameter Empirical Fisher Eigenspaces for 550B LLMs}

\author{%
  Qihong Lin\qquad Jiang Liu\qquad Zhi Zhou\qquad Huabing Yan\thanks{Corresponding author.} \\
  Huawei Technologies Co., Ltd. \\
  \texttt{\{linqihong1, liujiang56, zhouzhi1, yanhuabing\}@huawei.com}
}

\begin{document}

\maketitle

\input{sections/00_abstract}
\input{sections/01_intro}
\input{sections/02_background}
\input{sections/03_overview}
\input{sections/04_algorithm}
\input{sections/05_runtime}
\input{sections/06_evaluation}
\input{sections/07_related}
\input{sections/08_conclusion}

{\small
\bibliographystyle{plainnat}
\setlength{\bibsep}{0.4pt plus 0.2pt}
\bibliography{references}
}

\clearpage
\appendix
\numberwithin{table}{section}
\numberwithin{figure}{section}
\numberwithin{equation}{section}

\section*{Appendix Overview}
\begin{center}
\small
\begin{tabularx}{\linewidth}{@{}l X l@{}}
\toprule
\textbf{Appendix} & \textbf{Contents} & \textbf{Main Text} \\
\midrule
\textbf{Appendix~\ref{app:algorithm}} & Hardware-agnostic \DLASFD{} pseudocode and algorithm hyperparameters across all five models & \S\ref{sec:algorithm} \\
\textbf{Appendix~\ref{app:proofs}} & Full proofs of Propositions 1--4 and Corollary 1a (split-rank re-orthogonalization) & \S\ref{sec:algorithm} \\
\textbf{Appendix~\ref{app:spectral}} & Spectral energy profiles across five architectures and stop-gradient decay measurements & \S\ref{sec:overview}, \S\ref{sec:eval_acc} \\
\textbf{Appendix~\ref{app:runtime}} & Selective mixed-precision policies and system runtime mechanism summary & \S\ref{sec:runtime} \\
\textbf{Appendix~\ref{app:wallclock}} & Full wall-clock runtimes (including initialization) and 550B strong-scaling breakdown & \S\ref{sec:eval_e2e}, \S\ref{sec:eval_scaling} \\
\textbf{Appendix~\ref{app:fidelity}} & Distributed FP64 eight-group numerical fidelity and pure-FP32 posterior verification & \S\ref{sec:eval_acc} \\
\textbf{Appendix~\ref{app:stratedit}} & Closed-loop downstream \StratEdit{} solver replacement results across four benchmarks & \S\ref{sec:eval_stratedit} \\
\bottomrule
\end{tabularx}
\end{center}
\clearpage

\input{sections/A_algorithm}
\input{sections/B_proofs}
\input{sections/C_spectral_profile}
\input{sections/D_runtime_details}
\input{sections/E_wallclock_scaling}
\input{sections/F_fidelity_details}
\input{sections/G_stratedit}

\end{document}

%% file: sections/00_abstract.tex
\begin{abstract}
Recent work shows that the leading eigenspace of the full-parameter empirical Fisher matrix captures the steepest cross-layer update directions in large language models, enabling mechanistic curvature diagnosis and reinforcement-learning-free (RL-free) static weight editing. On half-trillion-parameter (550B) sparse Mixture-of-Experts (MoE) models, however, conventional iterative eigensolvers that preserve cross-layer coupling must repeatedly sweep all parameters and maintain tens of terabytes of Krylov basis vectors, resulting in out-of-memory (OOM) failures or multi-day runtimes. Because the empirical Fisher matrix exhibits an extremely tall-and-thin low-rank dual structure and concentrates its dominant spectral energy in a small subset of shared parameters, we propose \textbf{FisherAcc}, an algorithm--system co-design framework. Algorithmically, FisherAcc uses single-pass dual lifting to compress repeated full-parameter weight-gradient backpropagation down to a single pass, and introduces MoE split-rank lifting to cut routed-expert outer-product compute and temporary shard volume by 40\%. At the system level, built around this sole multi-direction streaming backward pass, FisherAcc coordinates static reuse with four-tier storage, on-chip fused kernels, a five-track asynchronous pipeline with on-demand persistence, and swapless multi-NUMA host page-table governance. On Ascend~910B clusters, FisherAcc completes full-parameter decomposition across five architectures from 0.6B to 550B in 1.48--18.1 minutes. On 0.6B--35B models it delivers 36.6$\times$--145$\times$ speedups over naive exact baselines; previously OOM 284B and 550B models finish in 7.85 and 18.1 minutes on 32~NPUs (full-parameter FP64 minimum principal-angle cosine 0.9994 against the synchronous reference), bringing half-trillion-scale second-order geometry into same-day multi-round iteration.
\end{abstract}

%% file: sections/01_intro.tex
\section{Introduction}
\label{sec:intro}

Second-order geometry defined by the leading eigenspace of the score-centered full-parameter empirical Fisher matrix provides an effective route to analyzing and steering long-chain reasoning in large language models without online reinforcement learning (RL) \citep{lin2026steepest,lin2026stratedit}. After centering per-trajectory gradients within each reasoning prompt across multiple sampled rollouts, the leading $k=3$ principal eigenvectors of the empirical Fisher matrix directly expose the steepest cross-layer coupled directions that separate reasoning behaviors. These directions diagnose high-curvature modules and parameter dynamics prior to training and drive training-free, label-free static weight editing (\StratEdit{}, \citealp{lin2026stratedit}). Bringing such full-parameter second-order methods into routine iteration on frontier-scale models requires reducing single-run turnaround from hours or days to roughly 20 minutes.

On half-trillion-parameter (550B) sparse Mixture-of-Experts (MoE) models, however, conventional full-parameter eigensolvers are prohibitively expensive. On DeepSeek-V4.1-Flash, storing a single BF16 backbone parameter direction requires 1.1~TB; a classical block Lanczos run (e.g., 10 steps with block width 3) accumulates 33--66~TB of Krylov basis vectors, far exceeding the 6~TiB host RAM of a four-node cluster and triggering immediate out-of-memory (OOM) failures. Even counting only the compute time of analytical Fisher--vector products, each iteration takes nearly one hour on 32~NPUs, pushing a 10-step budget beyond 8 hours. Existing compromises fall short in two directions. Structured curvature approximations such as K-FAC \citep{martens2015kfac}, LoGra \citep{choe2024logra}, and Asteria \citep{lu2026asteria} rely on layer-wise block-diagonal or Kronecker factorizations that sever the cross-layer coupling governing long-chain reasoning \citep{lin2026steepest}. General-purpose distributed offloading frameworks such as ZeRO-Infinity \citep{rajbhandari2021zeroinfinity} and SuperOffload \citep{lian2025superoffload} target single-direction training gradients; they neither eliminate repeated full-parameter sweeps nor optimize concurrent multi-direction outer products and terabyte-scale globally calibrated outputs (\S\ref{sec:related}).

From an operator-structure perspective, computing the empirical Fisher eigenspace does not require repeatedly sweeping all parameters. Its gradient factor $G \in \R^{d\times N}$ is far taller than it is wide ($d/N$ reaches $10^8$ at 550B), and its dominant spectral energy concentrates in shared non-routed parameters (the \emph{active core}) that constitute only 1.3\%--23.3\% of the backbone. Cross-scale spectral profiling further reveals a structural constraint: \textbf{during iterative search, one can skip weight gradients $dW$ for the 98.5\% routed experts, but activation gradients $dX$ must propagate intact through full model depth}. Guided by these properties, we present \textbf{FisherAcc}, an algorithm--system co-design framework. The algorithm layer (\S\ref{sec:algorithm}) preserves full-depth activation backpropagation while restricting iterative search to the active core, converging to an 80~KiB sample-space dual basis that is lifted back to full parameter space in one backward pass. The system runtime (\S\ref{sec:runtime}) is co-designed around this sole streaming multi-direction backward pass to resolve high-bandwidth memory (HBM) capacity and write amplification, cross-layer transfer stalls, and swapless host memory compaction stalls.

\begin{figure}[t]
  \centering
  \includegraphics[width=\linewidth]{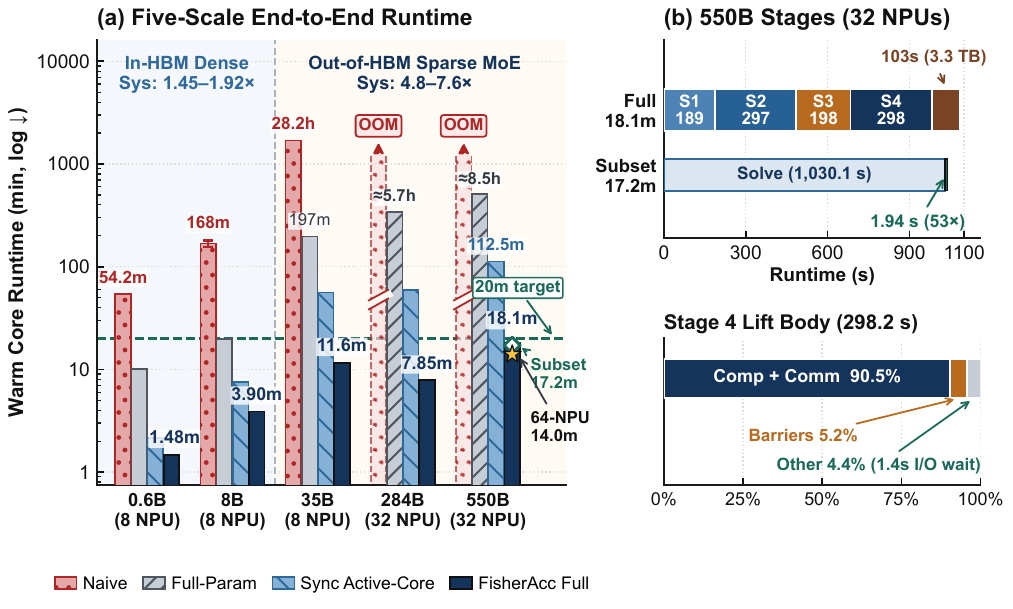}
  \caption{End-to-end runtime and speedup attribution of FisherAcc across five LLM scales (0.6B--550B). (a)~Equal-NPU end-to-end solve times showing the system-speedup inflection beyond the single-NPU HBM wall (broken open-top red bars indicate OOM for naive baselines at 284B and 550B; hatched bars denote 10-step full-parameter compute lower bounds; markers on 550B show 32-NPU Subset and 64-NPU Full). (b)~Stage breakdown and Stage~4 compute--communication utilization for a 32-NPU 550B full solve (18.1~min).}
  \label{fig:e2e}
\end{figure}

Evaluated on Ascend~910B Neural Processing Unit (NPU) clusters (Figure~\ref{fig:e2e}), FisherAcc brings full-parameter eigenspace computation across five heterogeneous architectures from 0.6B to 550B into the 1.48--18.1 minute window. Relative to naive exact baselines, it achieves 36.6$\times$--145$\times$ speedups on 0.6B--35B models. Previously OOM 284B and 550B models finish on 32~NPUs in 7.85 and 18.1 minutes (roughly 44$\times$ and 28$\times$ faster than same-stack 10-step full-parameter compute lower bounds), with a full-parameter FP64 minimum principal-angle cosine of 0.9994 against the synchronous reference. Cross-scale attribution shows that algorithmic reduction steadily delivers 2.7$\times$--5.8$\times$ workload savings across all scales. Once the working set crosses the single-NPU HBM wall, however, runtime speedups jump from 1.45$\times$--1.92$\times$ on in-HBM dense models to 4.8$\times$--7.6$\times$ on out-of-HBM sparse MoEs (6.2$\times$ at 550B), dominating end-to-end acceleration at extreme scale.

Our main contributions are threefold:
\begin{enumerate}
  \item \textbf{Single-pass dual lifting algorithm (\S\ref{sec:background}--\S\ref{sec:algorithm}):} We characterize the compute and memory bottlenecks of 550B empirical Fisher eigendecomposition and its backward derivative decoupling constraint, and propose the hardware-agnostic \DLASFD{} algorithm. \DLASFD{} reduces full-parameter weight-gradient backpropagation to one pass, cuts routed-expert lifting cost by 40\% via MoE split-rank two-step re-orthogonalization, and mathematically decouples global calibration from on-demand subset projection.
  \item \textbf{Out-of-HBM multi-direction runtime (\S\ref{sec:runtime}):} Around this sole multi-direction pass, we jointly address HBM write amplification, cross-layer transfer stalls, terabyte-scale persistence, and swapless NUMA page retention through tiered static caching, on-chip L2 fused execution, five-track asynchronous pipelining, and user-space \texttt{MAP\_PRIVATE} non-uniform memory access (NUMA) page-table governance.
  \item \textbf{Five-scale evaluation and closed-loop validation (\S\ref{sec:evaluation}):} Across five architectures (0.6B--550B), we measure minute-scale turnaround (1.48--18.1~min), the two-axis speedup inflection beyond the 64~GiB HBM wall, and strong-scaling memory phase transitions across 16$\to$64~NPUs. Full-parameter FP64 auditing reaches 0.9994 minimum cosine at 550B, and downstream \StratEdit{} replacement on 1,023 paired samples matches the 112.5~min synchronous reference with no significant accuracy difference ($p = 0.173$ Full, $0.795$ Subset).
\end{enumerate}

%% file: sections/02_background.tex
\section{Background and Performance Challenges}
\label{sec:background}

\subsection{Empirical Fisher Workload}
\label{sec:bg_workload}

Given a policy model $\pi_\theta$ with parameter dimension $d$, we sample $K$ independent response trajectories for each of $N_q$ reasoning prompts, yielding $N = N_q K$ total trajectories indexed by $i = (q, s)$. Let $g_i = \nabla_\theta \log \pi_\theta(y_{q,s}\mid x_q)$ denote the sequence log-likelihood gradient of trajectory $i$, and let $\tilde{g}_i = g_{q,s} - \frac{1}{K}\sum_{t=1}^{K} g_{q,t}$ be its within-prompt centered gradient. Within-prompt centering strips out static prompt-difficulty bias and isolates relative probability shifts across trajectories solving the same prompt \citep{lin2026steepest}. Given fixed prompt weights $w_q > 0$, the \textbf{score-centered empirical Fisher matrix} is defined as:
\begin{equation}
  F = \frac{1}{N}\sum_{i=1}^{N} w_{q(i)} \tilde{g}_i \tilde{g}_i^\top = G G^\top \in \R^{d\times d},
  \qquad
  G_{:,i} = \sqrt{\frac{w_{q(i)}}{N}}\,\tilde{g}_i \in \R^{d}.
  \label{eq:fisher_def}
\end{equation}
Our objective is to compute the leading $k=3$ orthonormal principal eigenvectors $\hat{U}_k = [\hat{u}_1, \hat{u}_2, \hat{u}_3] \in \R^{d\times 3}$ of the full-parameter operator $F$, maximizing the full-operator Rayleigh trace $\tr(\hat{U}_k^\top F \hat{U}_k)$.

Because $d$ reaches tens to hundreds of billions, explicitly materializing $F \in \R^{d\times d}$ is infeasible. Matrix-free iterative eigensolvers (such as block Lanczos or subspace iteration) apply $F$ implicitly through analytical Fisher--vector products (FVPs). For any $m$-column tangent matrix $Y \in \R^{d\times m}$, one block FVP decomposes into two corpus sweeps:
\begin{equation}
  F Y = G(G^\top Y) = \sum_{i=1}^{N}\sqrt{\frac{w_{q(i)}}{N}}\,
  \underbrace{\tilde{g}_i}_{\text{Pass B: weighted backward}}\,
  \underbrace{\left(\sqrt{\frac{w_{q(i)}}{N}}\,\tilde{g}_i^\top Y\right)}_{\text{Pass A: scalar projection } c_i^\top \in \R^{1\times m}}.
  \label{eq:fvp_two_pass}
\end{equation}
\begin{itemize}
  \item \textbf{Pass~A (Projection sweep):} Runs one forward--backward pass that projects each trajectory gradient onto the $m$ tangent vectors and centers projections within each prompt, producing only a tiny $N\times m$ scalar table $C = G^\top Y$ without materializing full-parameter gradients.
  \item \textbf{Pass~B (Weighted accumulation sweep):} Runs a second forward--backward pass using row $i$ of $C$ as $m$ scalar weights to concurrently accumulate $m$ activation--gradient outer products in every layer. Because within-prompt centering enforces zero column sums within each prompt ($\sum_{s=1}^K c_{q,s} = \mathbf{0}$), we have the exact identity $\sum_s \tilde{g}_{q,s} c_{q,s}^\top = \sum_s g_{q,s} c_{q,s}^\top$. Pass~B therefore never needs to form or store per-prompt mean gradients $\bar{g}_q \in \R^d$ in parameter space.
\end{itemize}

\subsection{Algorithmic and System Execution Bottlenecks}
\label{sec:bg_challenges}

Classical block eigensolvers repeat these two-pass full-parameter sweeps for $O(10\text{--}20)$ iterations while maintaining a growing parameter-space Krylov orthonormal basis. Scaling this workload to a 550B sparse MoE (DeepSeek-V4.1-Flash: 551.8B backbone, 384 routed experts across 40 layers, plus a 197B-parameter, 394~GB sparse conditional memory table Engram, totaling roughly 1.5~TB of working set) exposes one algorithmic complexity bottleneck (\textbf{C1}) tightly coupled with three heterogeneous system bottlenecks (\textbf{C2--C4}), summarized in Table~\ref{tab:challenges}.

\begin{table}[t]
\centering
\caption{Algorithmic complexity bottleneck (C1) and system execution bottlenecks (C2--C4) of full-parameter empirical Fisher decomposition at 550B scale.}
\label{tab:challenges}
\small
\setlength{\tabcolsep}{4.5pt}
\begin{tabularx}{\linewidth}{@{}l >{\raggedright\arraybackslash}p{3.0cm} >{\raggedright\arraybackslash}p{3.5cm} >{\raggedright\arraybackslash}X c@{}}
\toprule
\textbf{Category} & \textbf{Challenge} & \textbf{Root Cause} & \textbf{Scale Contradiction at 550B} & \textbf{Sec.} \\
\midrule
\textbf{Algorithm} &
\textbf{C1.} Repeated full-param sweeps \& basis blow-up &
Classical iteration sweeps all parameters each step; parameter-space Krylov basis grows linearly with steps &
98.5\% of backbone is routed experts; one analytical full-param FVP takes 50.8~min (10 steps $\approx$8.5~h compute alone); 30 basis vectors (10 steps $\times$ width 3) require 33--66~TB, exceeding 6~TiB cluster RAM and causing OOM &
\S\ref{sec:algorithm} \\
\addlinespace[4pt]
\textbf{System} &
\textbf{C2.} Multi-direction HBM write amplification \& capacity wall &
Model working set exceeds device HBM; $m$ concurrent outer products amplify off-chip traffic &
8-NPU node HBM totals 512~GiB vs.\ 1.5~TB working set (1.1~TB backbone + 0.4~TB Engram); PyTorch Autograd repeatedly materializes intermediate \texttt{dW} to HBM for $m\in\{3,5,8\}$, becoming memory-bound &
\S\ref{sec:sys_storage}--\S\ref{sec:sys_kernels} \\
\addlinespace[4pt]
\textbf{System} &
\textbf{C3.} Cross-layer transfer stalls \& TB-scale output &
Cold-weight reads, microbatch H2D, EP communication, and D2H offload stall compute; global calibration blocks per-layer flush &
Serial execution leaves compute frequently idle; final synthesis must wait for the 40-layer global Gram reduction, and top-3 ($k=3$) full persistence writes 3.3~TB &
\S\ref{sec:sys_pipeline} \\
\addlinespace[4pt]
\textbf{System} &
\textbf{C4.} Swapless multi-NUMA host memory stalls &
Large transient host buffers allocated and freed across 40 layers trigger OS physical-page retention and compaction &
On swapless 1.5~TiB 8-NUMA hosts, anonymous shared pages silently retain $>$500~GiB; dropping below the availability floor triggers synchronous \texttt{kcompactd} stalls causing 5--10$\times$ per-layer slowdowns &
\S\ref{sec:sys_os} \\
\bottomrule
\end{tabularx}
\end{table}

These four bottlenecks reinforce one another. System offloading alone cannot remove repeated full-parameter sweeps or multi-terabyte Krylov bases; conversely, even after algorithmic reduction compresses full-parameter backpropagation to one pass, streaming multi-direction execution still hits HBM write amplification, transfer stalls, and OS memory compaction. Resolving all four requires joint algorithm--system co-design.

%% file: sections/03_overview.tex
\clearpage
\section{FisherAcc Two-Layer Architecture Overview}
\label{sec:overview}

\begin{figure}[t]
  \centering
  \includegraphics[width=\linewidth]{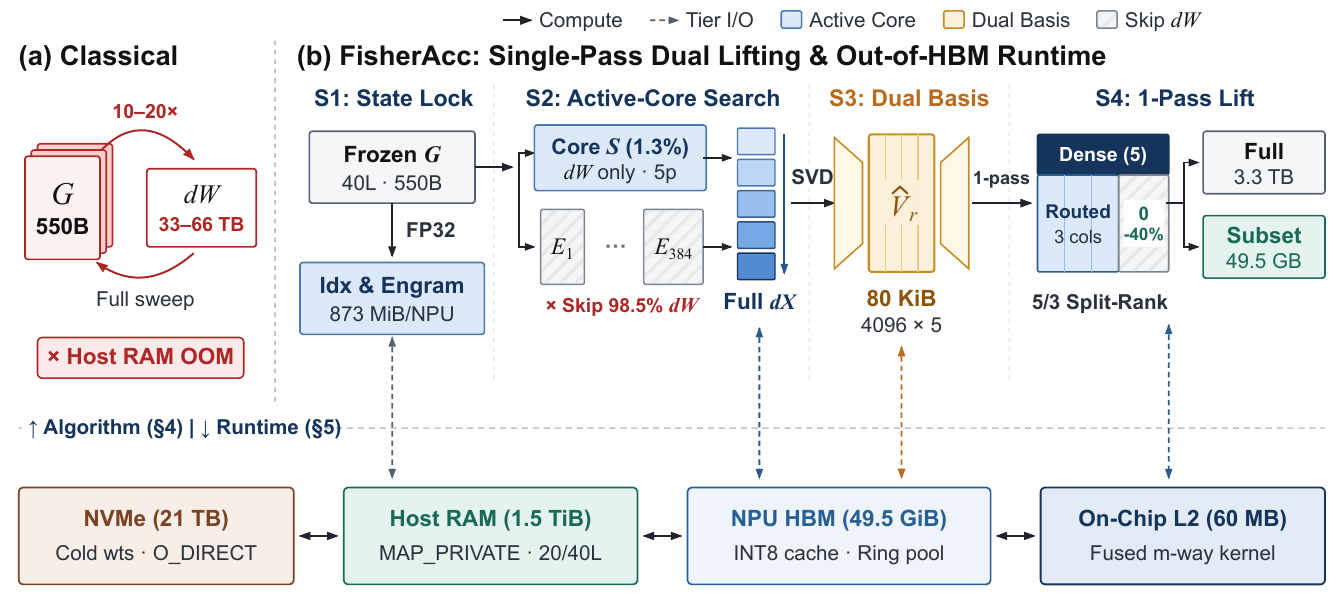}
  \caption{FisherAcc two-layer architecture and four-stage execution flow. (a)~Classical full-parameter block iteration sweeps all weights repeatedly and accumulates 33--66~TB of Krylov bases, causing Host RAM OOM. (b)~The upper \DLASFD{} layer compresses search into an 80~KiB dual basis and executes a single full-parameter lifting pass, while the lower runtime coordinates four-tier storage, on-chip fused kernels, five-track async pipelining, and host page-table governance.}
  \label{fig:overview}
\end{figure}

\subsection{Algorithmic Structure and Static Execution Properties}
\label{sec:overview_props}

FisherAcc addresses C1--C4 by exploiting two mathematical properties of the empirical Fisher operator and one static execution characteristic of the workload.

\paragraph{Low-rank primal--dual structure ($d \gg N$).}
The empirical Fisher gradient factor $G \in \R^{d\times N}$ is extraordinarily tall and thin: at 550B, the parameter-to-trajectory ratio $d/N$ reaches $1.35\times 10^8$. Under the compact singular value decomposition (SVD) $G = U\Sigma V^\top$, the $d\times d$ parameter-space operator $F = GG^\top$ and the $N\times N$ sample-space dual Gram matrix $\mathcal{K} = G^\top G$ share identical nonzero eigenvalues. Full-parameter principal eigenvectors are uniquely recovered from the sample right singular basis via $U = G V \Sigma^{-1}$. Multi-round iterative search can therefore converge to an 80~KiB sample-space dual basis before lifting to full parameter space in one final pass.

\paragraph{Shared-parameter energy concentration and backward derivative decoupling.}
Spectral profiling across five heterogeneous architectures (0.6B--550B; Appendix~\ref{app:spectral}) identifies two empirical patterns:
\begin{itemize}
  \item \textbf{High-broadcast shared parameters carry the dominant spectrum:} Governed by token broadcast coverage, parameters shared across all tokens (normalizations, residual mixing matrices, and dense projections) exhibit over ten orders of magnitude higher per-parameter curvature density than sparsely routed experts. Shared non-routed parameters (the \textbf{active core $S$}), making up only 1.3\%--23.3\% of the backbone, carry the bulk of principal eigenvector energy (97.9\%--99.2\% across Modes~1--3 at 550B). Routed experts still retain non-negligible energy in some architectures (e.g., 23.4\% of Mode~1 at 284B), so the active core only accelerates search while final eigenvectors are always lifted in full parameter space.
  \item \textbf{Full-depth activation backpropagation and depth coverage:} Although routed-expert weight gradients $dW$ are individually weak, the routed experts selected by each token still form the core feedforward pathway. Cutting activation gradient propagation through routed experts (stop-gradient) on the 40-layer 35B model degrades shallow-layer activation-gradient cosine to 0.169 and dense weight-gradient cosine to 0.545. Depth-wise energy distributions also vary sharply across architectures, spanning front-heavy, mid-layer dead-zone, back-heavy, and 550B single-pass Manifold-Constrained Hyper-Connections (mHC) entry-monopole regimes (Appendix~\ref{app:spectral}). Truncating deep active-core layers under strong entry polarization causes severe deep-layer drift (\S\ref{sec:eval_alg}). Accordingly, \textbf{search may skip weight gradients $dW$ for the 98.5\% routed experts, but activation gradients $dX$ must flow intact across all layers}, while layer pruning is restricted to architectures where spectral profiling reveals a low-energy dead zone (\S\ref{sec:eval_limits}).
\end{itemize}

\paragraph{Frozen-weight, static-corpus cross-pass reuse.}
Unlike training, which updates weights and draws fresh batches every step, empirical Fisher decomposition keeps both weights and corpus completely frozen throughout execution. The runtime can therefore latch discrete routing decisions and sparse-attention indices during a single strict-FP32 forward pass, compact read-only sparse memory tables zero-copy onto corpus-hit rows, and cache routed activations across search passes. Together, these steps eliminate redundant forward compute, cross-device communication, and mixed-precision routing drift (\S\ref{sec:sys_storage}).

\subsection{Two-Layer Co-Design and Four-Stage Execution Flow}
\label{sec:overview_arch}

FisherAcc comprises an upper \textbf{\DLASFD{} algorithm layer (\S\ref{sec:algorithm})} and a lower \textbf{FisherAcc system runtime (\S\ref{sec:runtime})}, bridged through a four-stage computation graph, active-core coordinate masks, and $m$-way outer-product/projection primitives (Figure~\ref{fig:overview}).

All five heterogeneous architectures (0.6B--550B) share this four-stage skeleton and activate specialized modules based on model structure and memory footprint. The algorithm layer enables adaptive shifted polynomial filtering on strongly entry-polarized models and split-rank lifting on sparse MoEs. Once the working set exceeds single-NPU HBM, the system layer enables four-tier storage, five-track asynchronous pipelining, and \texttt{MAP\_PRIVATE} page-table governance, while locking numerically sensitive operators to IEEE FP32 (per-model configurations in Appendices~\ref{app:alg_cfg} and \ref{app:sys_cfg}).

%% file: sections/04_algorithm.tex
\section{Algorithm Design: Single-Pass Dual Lifting (\DLASFD{})}
\label{sec:algorithm}

To eliminate repeated full-parameter sweeps and multi-terabyte Krylov bases (\textbf{C1}), \textbf{Dual-Lifting Active-Subspace Fisher Decomposition (\DLASFD{})} compresses full-parameter weight-gradient backpropagation down to exactly one pass through four mathematical mechanisms (Figure~\ref{fig:algorithm}; hardware-agnostic pseudocode in Appendix~\ref{app:algorithm}, complete proofs in Appendix~\ref{app:proofs}).

\subsection{Frozen-Operator Linearization and Sparse Support Invariance}
\label{sec:alg_linearize}

With both model weights and evaluation corpus completely frozen, all discrete selection paths (Top-$k$ expert routing decisions and sparse-attention indices) are uniquely determined by the input. Stage~1 performs a single deterministic forward pass to lock this piecewise-linear path, inducing a \textbf{deterministic linear gradient operator $G \in \R^{d\times N}$} over all continuous parameters so that every subsequent stage evaluates the exact same empirical Fisher operator $F = G G^\top$.

Simultaneously, for ultra-large sparse conditional memory tables (such as the 197B-parameter Engram table at 550B), the set of hashed rows hit by the corpus is uniquely fixed by the frozen corpus token IDs, and unhit rows have identically zero partial derivatives across all $N$ trajectories. Restricting outer-product accumulation and global Gram reduction to this hit-row support set $\Omega$ is \textbf{algebraically identical} to operating on the full dense memory table (Appendix~\ref{app:proofs}, Proposition~\ref{prop:engram}), eliminating over 99.7\% of zero-gradient row work.

\subsection{Active-Core Search with Intact Full-Depth Activation Backpropagation}
\label{sec:alg_search}

\begin{figure}[t]
  \centering
  \includegraphics[width=\linewidth]{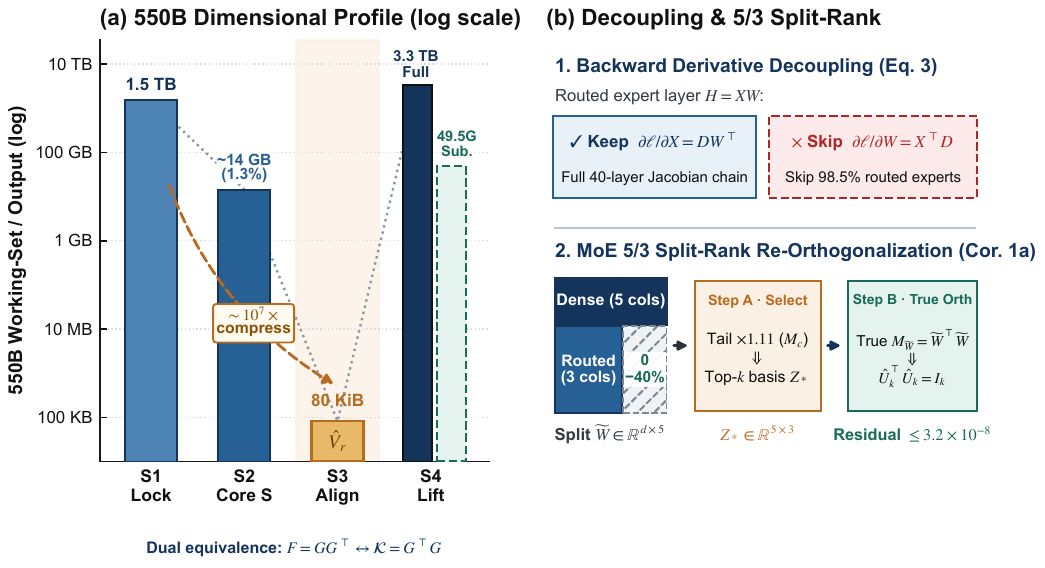}
  \caption{Algorithmic design of \DLASFD{}. (a)~Log-scale working-set and output profile across the four stages at 550B, compressing iterative search into an 80~KiB sample-space dual basis ($\sim 10^7\times$ reduction from 1.5~TB) so that full-parameter $dW$ backpropagation executes only once. (b)~Backward derivative decoupling in Eq.~\eqref{eq:deriv_decouple} (retaining full-depth $dX$ while skipping 98.5\% routed-expert $dW$) and MoE 5/3 split-rank two-step re-orthogonalization.}
  \label{fig:algorithm}
\end{figure}

Consider a routed-expert linear projection $H = XW$ in any layer; its backward pass consists of two derivatives with distinct responsibilities (Figure~\ref{fig:algorithm}b, top):
\begin{equation}
  \frac{\partial \ell}{\partial X} = D W^\top,
  \qquad
  \frac{\partial \ell}{\partial W} = X^\top D.
  \label{eq:deriv_decouple}
\end{equation}
Equation~\eqref{eq:deriv_decouple} decouples activation gradients from weight gradients. Stage~2 keeps the left-hand activation gradient $dX = D W^\top$ intact to preserve the full-depth Jacobian chain across all layers, skips the right-hand weight gradient $dW = X^\top D$ for the 98.5\% routed experts at 550B, and accumulates weight gradients only on the shared active core $S$ (1.3\%--23.3\% of the backbone). Along the sample axis, the algorithm retains all $N_q$ prompts to eliminate heavy-tailed inter-prompt variance and samples $K' \ge 3$ trajectories uniformly without replacement within each prompt to form the coarse-set operator $F_S^{(c)} = G_S^{(c)} (G_S^{(c)})^\top$. Proposition~\ref{prop:subsampling} (Appendix~\ref{app:proofs}) proves that within-prompt subsampling without replacement scales the expected operator by the deterministic constant $\frac{(K'-1)/K'}{(K-1)/K}$ without rotating the expected eigenspace.

For the iterative kernel, 0.6B--284B models use standard block Lanczos. At 550B, where the entry monopole induces an extreme condition number, we employ a narrow-width ($b=8$) \textbf{5-pass adaptive shifted subspace filter (\AutoCheb{})}. Warm-started with response-length priors (using the known alignment between reasoning length and leading Fisher directions \citep{lin2026steepest}), \AutoCheb{} applies a degree-2 polynomial filter via two Ritz-shifted subspace iterations with QR re-orthogonalization:
\begin{equation}
  Q_0 = \orth\!\big(G_S^{(c)} Z_0\big),
  \qquad
  Q_{t+1} = \orth\!\big((F_S^{(c)} - \mu_{t+1} I) Q_t\big),
  \quad t \in \{0, 1\}.
  \label{eq:autocheb}
\end{equation}
Each step sets $\mu_{t+1}$ automatically from the current Ritz eigenvalues (Appendix~\ref{app:alg_pseudo}), pulling low-eigenvalue tail components toward zero while passing the leading eigenvectors with high gain. Compared to a wide-block Lanczos run with equal compute budget (24 columns), \AutoCheb{} maintains only 8 active-core basis columns ($3\times$ smaller) and reliably captures deep-layer and routed-expert modes beneath strong entry polarization.

\subsection{Full-Sample Dual Alignment and Single-Pass Full-Parameter Lifting}
\label{sec:alg_lift}

Given the active-core candidate basis $Q$, Stage~3 returns to all $N$ trajectories for a single active-core Pass~A projection $C = G_S^\top Q \in \R^{N\times b}$, removing coarse-set sampling variance. Taking the leading $r$ left singular vectors from the thin SVD of $C$ yields the orthonormal sample-space dual basis $\hat{V}_r \in \R^{N\times r}$. At 550B ($N=4{,}096$, $r=5$), $\hat{V}_r$ occupies just 80~KiB ($\sim 10^7\times$ smaller than the 1.5~TB parameter working set).

Stage~4 then executes \textbf{exactly one full-parameter weight-gradient backward lifting pass} over the complete model. In the uniform-rank regime (0.6B and 8B, $r=3$), it forms $W = G \hat{V}_r \in \R^{d\times r}$ and accumulates its $r\times r$ true Gram matrix $M_W = W^\top W = R \Lambda R^\top$. It then outputs globally orthonormal principal directions $\hat{U}_r = W R \Lambda^{-1/2}$ (with rotated sample dual basis $\tilde{V}_k = \hat{V}_r R_{:,1:k}$). Proposition~\ref{prop:dual_lift} (Appendix~\ref{app:proofs}) establishes three guarantees for single-pass lifting: (i)~exact global orthonormality $\hat{U}_r^\top \hat{U}_r = I_r$; (ii)~the Rayleigh-quotient lower bound $\hat{u}_j^\top F \hat{u}_j \ge \Lambda_{jj}$ together with the Ky~Fan variational upper bound; and (iii)~automatic one-step power-iteration principal-angle contraction $\tan\Theta_{\max}(\hat{U}_k, U_k^\star) \le (\sigma_{k+1}^\star/\sigma_k^\star)\tan\Theta_{\max}(\tilde{V}_k, V_k^\star)$ whenever a spectral gap exists.

\subsection{MoE Split-Rank Lifting and Global Calibration Decoupling}
\label{sec:alg_split}

On the three large sparse MoE models (35B, 284B, and 550B), the dual basis keeps $r=5$ columns to provide a two-column oversampling buffer for mode reordering. Computing all 5 columns for routed experts (over 90\% of the backbone) would inflate both lifting FLOPs and intermediate shard volume. Stage~4 therefore introduces two mechanisms (Figure~\ref{fig:algorithm}b, bottom):

\begin{enumerate}
  \item \textbf{MoE 5/3 split-rank lifting with true-metric two-step re-orthogonalization:} Dense parameters compute all $r=5$ columns, whereas routed experts and sparse memory tables compute only the leading $r_{\mathrm{routed}}=3$ columns. This forms the split-rank matrix $\widetilde{W} = [G_D \hat{V}_{1:5};\; G_E \hat{V}_{1:3}, \mathbf{0}]$, cutting routed-expert outer-product compute and temporary shard volume by 40\%. To offset slight energy underestimation on the last two truncated columns, the algorithm first extracts the top-$k=3$ orthonormal selection basis $Z_* \in \R^{5\times 3}$ on a Gram copy $M_c$ whose lower-right $(r_{\mathrm{routed}}+1):r$ block is scaled by $\alpha$. It then reverts the scaling and re-diagonalizes the \emph{true} full-model Gram metric $M_{\widetilde{W}} = \widetilde{W}^\top \widetilde{W}$ to obtain $C_{\mathrm{lift}}$ and output $\hat{U}_k = \widetilde{W} C_{\mathrm{lift}}$. Because final orthogonalization returns to the true metric $M_{\widetilde{W}}$, the output preserves exact global orthonormality $\hat{U}_k^\top \hat{U}_k = I_k$ (Appendix~\ref{app:alg_pseudo} and Appendix~\ref{app:proofs}, Corollary~\ref{cor:split_rank}).
  \item \textbf{Mathematical decoupling of global calibration and on-demand subset projection:} Full-model output ($\text{Full}: \hat{U}_k = \widetilde{W} C_{\mathrm{lift}}$) and dense-core subset output ($\text{Subset}: P_D \hat{U}_k = \widetilde{W}_D C_{\mathrm{lift}}$) share the exact same global calibration matrix $C_{\mathrm{lift}}$ solved from the full-model Gram $M_{\widetilde{W}}$. When a downstream workflow requires only dense-core coordinates, routed-expert shards can be freed immediately after contributing their local inner products to $M_{\widetilde{W}}$, preserving the exact global eigen-scale and orthonormality of full mode.
\end{enumerate}

Through these mechanisms, \DLASFD{} collapses multi-pass full-parameter sweeps and 33--66~TB Krylov bases into a single full-parameter backward pass and an 80~KiB dual bottleneck. This sole pass also dictates the runtime execution pattern: streaming a 1.5~TB working set through bounded HBM, concurrently accumulating $m\in\{3,5,8\}$ outer products per layer, resolving a cross-layer global Gram dependency with terabyte-scale output, and safely cycling hundreds of GiB of transient buffers on swapless multi-NUMA hosts. Section~\ref{sec:runtime} builds the co-designed runtime around this exact workload.

%% file: sections/05_runtime.tex
\section{System Runtime: Out-of-HBM Multi-Direction Streaming Execution}
\label{sec:runtime}

Built around the single-pass streaming workload of \DLASFD{}, the FisherAcc runtime resolves \textbf{C2--C4} across four layers: storage tiering and static reuse (\S\ref{sec:sys_storage}), on-chip multi-direction kernels (\S\ref{sec:sys_kernels}), asynchronous cross-layer execution (\S\ref{sec:sys_pipeline}), and host page-table reclamation (\S\ref{sec:sys_os}). Implementation details appear in Appendix~\ref{app:runtime}.

\subsection{Static Reuse, Four-Tier Storage, and Selective Mixed Precision}
\label{sec:sys_storage}

\paragraph{Static state latching, zero-copy compaction, and precision hygiene.}
To prevent mixed precision or hardware format transformations from altering discrete routing topologies across passes, the runtime explicitly disables implicit hardware \texttt{HF32} and private internal formats at every entry point (empirically, default \texttt{HF32} causes up to a 24\% single-layer MoE routing flip rate on 35B, breaking cross-pass operator consistency). Stage~1 then executes a single strict-FP32 forward pass that latches all routing decisions and sparse-attention indices once. Using sparse support invariance (\S\ref{sec:alg_linearize}), the 394~GB Engram memory table is zero-copy compacted by $\sim 430\times$ onto corpus-hit rows so it fits directly in device HBM. In Stage~2, the first backward pass quantizes routed activations across all 40 layers into INT8 in HBM, allowing the remaining four search passes to bypass redundant routed forward compute and EP communication. Upon entering Stage~3 full-sample alignment, this INT8 cache is explicitly discarded and recomputed at full fidelity so that low-bit quantization bias cannot contaminate the dual basis $\hat{V}_r$.

\begin{figure}[t]
  \centering
  \includegraphics[width=\linewidth]{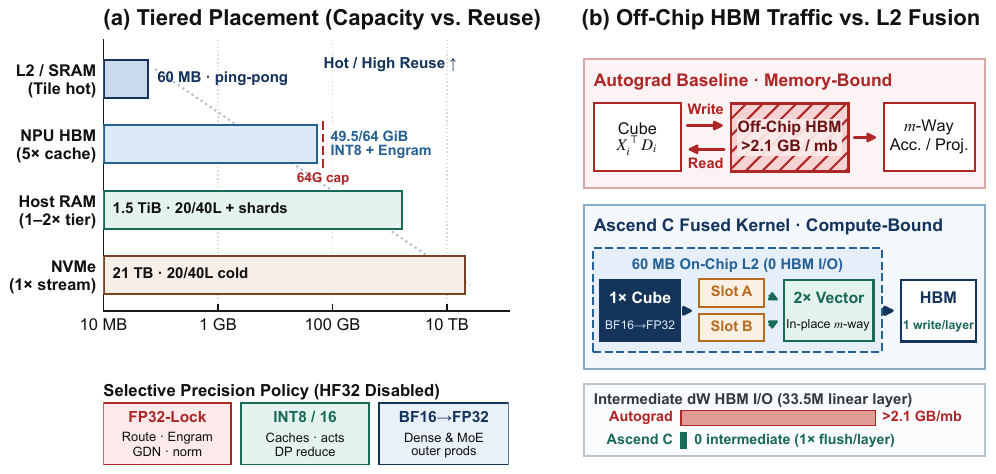}
  \caption{Four-tier storage placement, selective mixed precision, and Ascend~910B Ascend~C on-chip L2 fused kernel. (a)~Capacity-versus-reuse tier map (log capacity, top) and three-tier selective precision policy with \texttt{HF32} disabled (bottom). (b)~Off-chip HBM traffic comparison between PyTorch Autograd per-microbatch round-trips ($>$2.1~GB/mb) and the Ascend~C dual-slot L2 fused kernel (0 intermediate HBM I/O, 1 write/layer).}
  \label{fig:storage}
\end{figure}

\paragraph{Four-tier storage hierarchy and three-tier selective mixed precision.}
Drawing on the tiered offloading paradigm of ZeRO-Infinity \citep{rajbhandari2021zeroinfinity}, the runtime places the 1.5~TB working set top-down by cross-pass reuse frequency (Figure~\ref{fig:storage}a):
\begin{itemize}
  \item \textbf{On-chip SRAM / L2 (60 / 192~MB):} Hosts tiled $m$-way outer products and dual-slot ping-pong accumulation buffers, eliminating off-chip HBM write amplification for intermediate \texttt{dW}.
  \item \textbf{NPU HBM (550B 32-NPU peak locked at 49.5 / 64~GiB):} Holds the 5-pass-reused 40-layer INT8 routing cache, per-NPU compacted Engram hit-row table (873~MiB/NPU), active layer workspace, and read-only indices.
  \item \textbf{8-NUMA Host RAM (1.5~TiB/node):} Caches half of the cold routed weights (20/40 layers), coarse-set boundary activations, lifting intermediate shards, and shared read-only dense weights.
  \item \textbf{Local 3$\times$7~TB NVMe (8.4~GB/s aggregate cap):} Stores the remaining 20 layers of cold routed weights and absorbs direct streaming writes of final eigenvectors.
\end{itemize}

Aligned with operator numerical sensitivity (Figure~\ref{fig:storage}a, bottom), the runtime enforces a three-tier mixed-precision policy. Numerically sensitive operators (discrete routing, Gated Delta Network (GDN) long-sequence recurrence, Engram singular gating, and low-dimensional normalizations) are locked to IEEE FP32. Layer-boundary activations, cross-node routed reductions, and search routing caches use low-bit compression to halve memory and inter-node bandwidth. Stateless large-matrix outer products execute in BF16 matrix multiply with FP32 accumulation (per-model sensitivity mappings in Appendix~\ref{app:sys_cfg}).

\subsection{Autograd-Free Manual Runner and On-Chip Multi-Direction Fused Kernels}
\label{sec:sys_kernels}

Standard training computes a single backward gradient, whereas Pass~A and Pass~B in Eq.~\eqref{eq:fvp_two_pass} must concurrently evaluate $m\in\{3,5,8\}$ outer products or projections within every layer. Relying on PyTorch Autograd incurs dynamic graph dispatch overhead and repeatedly materializes and re-reads intermediate \texttt{dW} tensors in HBM across microbatches, degrading large linear projections into severely memory-bound kernels (Figure~\ref{fig:storage}b, top).

FisherAcc removes PyTorch Autograd from hotspot layers via an explicit autograd-free manual forward--backward runner and implements heterogeneous on-chip fused linear kernels in Ascend~C for Ascend~910B (Figure~\ref{fig:storage}b, bottom; summary in Appendix~\ref{app:sys_mech}). During execution, Cube units compute tiled BF16 outer products through FP32 accumulators into a 60~MB on-chip dual-slot ping-pong hot zone, while paired Vector units consume each tile in place to perform $m$-way FP32 weighted accumulation (Pass~B) or inner-product projection (Pass~A). Intermediate gradient tiles stay entirely on chip without round-tripping to off-chip HBM: for a single 33.5M-parameter linear projection, this eliminates over 2.1~GB of HBM traffic per microbatch and writes the reduced result only once per layer, returning the operator to the compute-bound regime. For normalizations, attention softmax, and residual-mixing backward passes, bitwise-exact BiShengHIR Triton fused kernels eliminate fine-grained launch overhead without introducing numerical drift.

\subsection{Five-Track Asynchronous Pipeline and Dual-Mode Persistence}
\label{sec:sys_pipeline}

Once per-layer compute is accelerated, the 40-layer timeline remains fragmented by idle bubbles from cold-weight disk reads, microbatch H2D copies, expert \texttt{All-to-All} communication, and D2H offloading, while the global Gram dependency keeps intermediate shards alive across layers and requires 3.3~TB of full-mode disk output.

\begin{figure}[t]
  \centering
  \includegraphics[width=\linewidth]{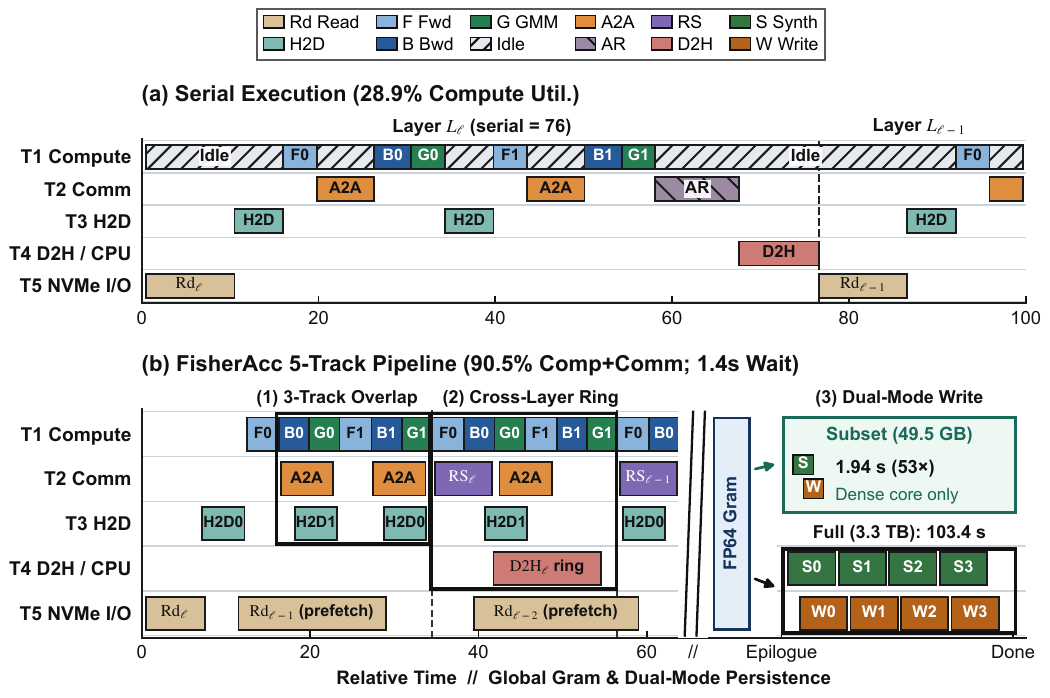}
  \caption{Five-track compute--communication--I/O asynchronous pipeline and dual-mode persistence timeline. Tracks T1--T5 correspond to NPU compute, collective communication, microbatch H2D, host D2H/CPU, and local NVMe I/O: (a)~serial execution leaves NPU compute idle between transfers; (b)~FisherAcc eliminates bubbles via 3-track microbatch overlap, dual-slot cross-layer reduction, and Full/Subset dual-mode output.}
  \label{fig:pipeline}
\end{figure}

\paragraph{Padding-free packing, five-track async pipelining, and dual-slot ring pool.}
Inspired by asynchronous scheduling in DualPipe \citep{deepseek2024v3} and FlashAttention-3 \citep{shah2024flashattention3}, the runtime first applies 1D variable-length Longest-Processing-Time (LPT) minimax microbatch packing so that 0\% padding tokens enter MoE routing and tail microbatches stay load-balanced. On top of this schedule, five independent hardware queues (compute, collective communication, microbatch H2D, host D2H/CPU, and local NVMe I/O) execute concurrently (Figure~\ref{fig:pipeline}b). Within each layer, a double-buffered prefetch stream stages the next microbatch's activations one step ahead, the communication stream interleaves expert \texttt{All-to-All} with MoE grouped GEMMs, and the storage track prefetches the next layer's cold weights in parallel. Across layer boundaries, over one hundred dense parameter tensors per layer are coalesced into a single contiguous 1D slab so one hierarchical \texttt{reduce\_scatter} replaces hundreds of fragmented \texttt{AllReduce} calls. To avoid cross-stream delayed reclamation inflating device memory over 40 layers, the runtime replaces default cross-stream reference counting with an explicit dual-slot ring pool and non-blocking event polling (Appendix~\ref{app:sys_mech}), locking peak HBM at 49.5~GiB while hiding the previous layer's reduction and D2H copy behind the next layer's compute.

\paragraph{Dual-mode persistence (Full vs.\ Subset).}
Directly realizing the global calibration decoupling of \S\ref{sec:alg_split}, the runtime exposes two persistence modes sharing the identical full-model calibration matrix $C_{\mathrm{lift}}$ (Table~\ref{tab:dual_mode}, Figure~\ref{fig:pipeline}b~(3)).

\begin{table}[t]
  \centering
  \caption{Comparison of dual-mode persistence under decoupled global calibration (550B, 32 NPUs).}
  \label{tab:dual_mode}
  \small
  \setlength{\tabcolsep}{4.5pt}
  \begin{tabularx}{\linewidth}{@{}l >{\raggedright\arraybackslash}p{4.3cm} r >{\raggedright\arraybackslash}X >{\raggedright\arraybackslash}p{3.4cm}@{}}
    \toprule
    \textbf{Mode} & \textbf{Shard Lifecycle} & \textbf{Disk Vol.} & \textbf{Core Mechanism} & \textbf{Target Use Case} \\
    \midrule
    \textbf{Full} &
    All dense and sparse lifting shards persist in RAM/disk until global $C_{\mathrm{lift}}$ is solved &
    3.3~TB &
    Multi-threaded C++ fused synthesizer streams synthesis directly to 3$\times$ NVMe via \texttt{O\_DIRECT} &
    Per-parameter FP64 audit; high-routed-energy models (e.g., 284B) \\
    \addlinespace[4pt]
    \textbf{Subset} &
    Routed-expert shards freed immediately after on-chip global Gram accumulation ($\sim$400~GB/node saved) &
    49.5~GB &
    Synthesizes and writes only the 1.50\% non-routed backbone coordinates (1.3\% active core plus embeddings and \texttt{lm\_head}) $P_D\hat{U}_k$ with exact global eigen-scale &
    Routing-frozen dense-core static weight editing (e.g., \StratEdit{}) \\
    \bottomrule
  \end{tabularx}
\end{table}

\subsection{Swapless Multi-NUMA Host Page-Table Governance}
\label{sec:sys_os}

Even after eliminating NPU-side pipeline bubbles, 550B execution on swapless 1.5~TiB 8-NUMA servers still suffered sudden 5--10$\times$ per-layer slowdowns midway through the run, adding over ten minutes to end-to-end latency.

\begin{figure}[t]
  \centering
  \includegraphics[width=\linewidth]{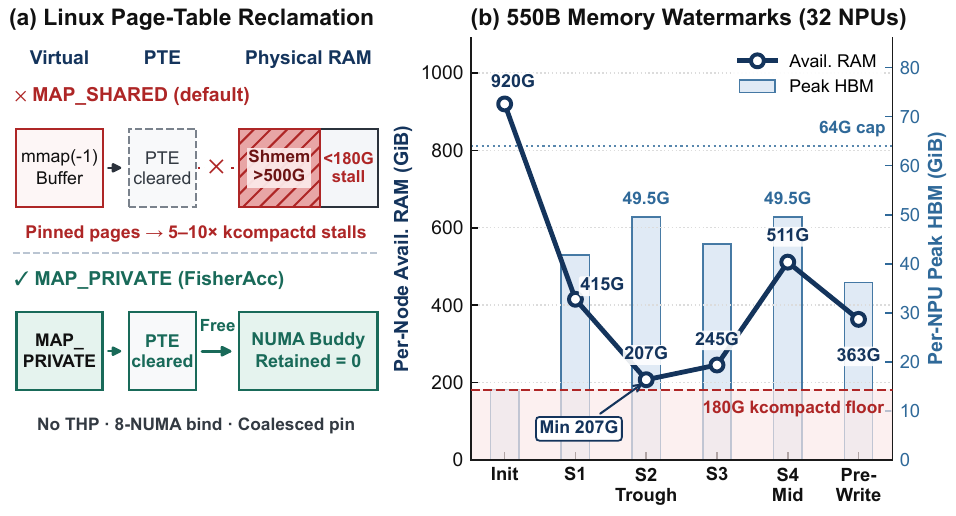}
  \caption{Linux swapless 8-NUMA host page-table reclamation semantics and measured 550B memory watermarks. (a)~Physical-page reclamation difference between anonymous \texttt{MAP\_SHARED} and \texttt{MAP\_PRIVATE} under \texttt{MADV\_DONTNEED}. (b)~Measured per-node available RAM (minimum 207~GiB, staying above the 180~GiB compaction floor throughout) and peak per-NPU HBM (locked at 49.5~GiB) during a 32-NPU 550B full solve.}
  \label{fig:os_mem}
\end{figure}

Page-table profiling uncovered a Linux semantic pitfall common to Python \texttt{mmap}-based large-scale streaming offload runtimes (Figure~\ref{fig:os_mem}a). Offload runtimes frequently allocate large anonymous buffers via \texttt{mmap.mmap(-1, size)} to avoid heap fragmentation, but on Linux this interface defaults to an anonymous \texttt{MAP\_SHARED} mapping backed by \texttt{tmpfs/Shmem}. Under Linux virtual memory semantics, issuing \texttt{madvise(MADV\_DONTNEED)} on a \texttt{shmem}-backed shared mapping only clears process page-table entries (PTEs) while leaving underlying physical pages pinned in \texttt{Shmem} rather than returning them to the NUMA buddy allocator (reclamation instead requires hole-punching via \texttt{MADV\_REMOVE}). Across 40 layers, retained \texttt{Shmem} pages quickly exceed 500~GiB per node; once node-available RAM drops below the 180~GiB threshold, cross-NUMA allocations trigger synchronous kernel memory compaction (\texttt{kcompactd}), stalling both compute dispatch and async prefetch threads.

Because intra-process transient offload buffers need not be shared across processes (per-node read-only dense weights shared by 8 local NPUs reside separately in \texttt{/dev/shm}), FisherAcc explicitly switches all transient host buffers to \texttt{MAP\_PRIVATE | MAP\_ANONYMOUS} with zero kernel modifications. Physical frames are served directly from the local NUMA buddy allocator, and issuing \texttt{MADV\_DONTNEED} at each layer boundary synchronously clears PTEs and immediately reclaims physical pages via a dedicated pure-OS background thread. Combined with disabling Transparent Huge Pages (THP), 8-NUMA core pinning, and coalesced pinned-memory slabs (Appendix~\ref{app:sys_mech}), per-node available RAM stays at or above 207~GiB throughout execution (Figure~\ref{fig:os_mem}b), completely eliminating synchronous compaction stalls.
\FloatBarrier

%% file: sections/06_evaluation.tex
\section{Evaluation}
\label{sec:evaluation}

\subsection{Experimental Setup}
\label{sec:eval_setup}

\paragraph{Hardware cluster and model workloads.}
All experiments run on Ascend~910B clusters (64~GiB HBM per NPU) using CANN~9.1+, PyTorch/\texttt{torch\_npu}, BiShengHIR Triton, and Ascend~C, with implicit low-precision transforms disabled per \S\ref{sec:sys_storage}. Models from 0.6B to 35B run on single 4--8 NPU nodes (with 16~NPUs for 35B scaling). The 284B and 550B models run on 2--8 eight-NPU nodes connected via intra-node Huawei Cache Coherent System (HCCS) interconnects and inter-node RDMA over Converged Ethernet (RoCE). Each node provides 8-NUMA 1.5~TiB swapless host RAM and 3$\times$7~TB local NVMe drives, using fixed 8-way expert parallelism (\texttt{EP=8}) and cross-node data parallelism (\texttt{DP} scaling with node count). Table~\ref{tab:models} summarizes the five heterogeneous architectures and MATH \citep{hendrycks2021math} workloads (DeepSeek-V4.1-Flash has a 551.8B backbone and 197B Engram tables, totaling 748.8B parameters).

\begin{table}[t]
  \centering
  \caption{Five-scale heterogeneous evaluation models, MATH workloads, and default cluster configurations.}
  \label{tab:models}
  \scriptsize
  \setlength{\tabcolsep}{3pt}
  \begin{tabularx}{\linewidth}{@{} >{\raggedright\arraybackslash}p{2.35cm} c >{\raggedright\arraybackslash}X >{\centering\arraybackslash}p{1.95cm} c >{\centering\arraybackslash}p{1.65cm} @{}}
    \toprule
    \textbf{Model} & \textbf{Backbone} & \textbf{Architectural Features} & \shortstack{\textbf{Workload}\\($N_q{\times}K{=}N$ / tok)} & \shortstack{\textbf{Active}\\\textbf{Core}} & \shortstack{\textbf{Default}\\\textbf{Cluster}} \\
    \midrule
    \textbf{Qwen3-0.6B} \citep{yang2025qwen3} & 0.596B & 28L dense Transformer & $512{\times}16{=}8{,}192$\newline 5.44M tok & 15.8\% & 1 node,\newline 8 NPUs \\
    \addlinespace[2pt]
    \textbf{Qwen3-8B} \citep{yang2025qwen3} & 8.19B & 36L dense Transformer & $128{\times}16{=}2{,}048$\newline 1.91M tok & 23.3\% & 1 node,\newline 8 NPUs \\
    \addlinespace[2pt]
    \textbf{Qwen3.5-35B-A3B} \citep{qwen2026qwen35} & 34.7B & 40L (30 GDN \citep{yang2025gdn} + 10 full attn), 256E Top-8 MoE & $512{\times}8{=}4{,}096$\newline 6.25M tok & 2.9\% & 1 node, 8 NPUs\newline (to 16) \\
    \addlinespace[2pt]
    \textbf{DeepSeek-V4.0-Flash} \citep{deepseek2026v4} & 284.4B & 43L 4-stream mHC + compressed Multi-Query Attention (MQA) + 256E Top-6 MoE & $512{\times}8{=}4{,}096$\newline 2.13M tok & 2.1\% & 4 nodes, 32 NPUs\newline (\texttt{DP=4}) \\
    \addlinespace[2pt]
    \textbf{DeepSeek-V4.1-Flash} \citep{deepseek2026v41} & \shortstack{551.8B\\\textit{(748.8B tot.)}} & 40L single-pass mHC + Compressed Sparse Attention~2 (CSA2) + 384E Top-6 MoE + 394~GB Engram & $512{\times}8{=}4{,}096$\newline 2.83M tok & 1.3\% & 4 nodes, 32 NPUs\newline (16 / 64) \\
    \bottomrule
  \end{tabularx}
\end{table}

\paragraph{Timing convention and baseline protocol.}
Main tables report warm-core end-to-end solve time on exclusive nodes (covering all four stages and disk persistence, excluding one-time environment startup and kernel compilation; complete wall-clock times including initialization appear in Appendix~\ref{app:wallclock}). To attribute algorithmic and system gains cleanly on identical hardware, we construct three baselines:
\begin{itemize}
  \item \textbf{Naive Baseline:} Out-of-the-box exact full-parameter solvers (FP32 finite-difference FVPs for 0.6B/8B; converged FP32 Lanczos for 35B; OOM for 284B/550B).
  \item \textbf{Full-Parameter Baseline:} Same analytical FVP execution stack with \DLASFD{} disabled. Because 10-step full-parameter Krylov bases at 284B and 550B exceed cluster RAM, we report 10$\times$ the measured single-step analytical FVP time (34.2 and 50.8~min) as a fixed-budget compute lower bound.
  \item \textbf{Synchronous Active-Core Baseline:} Enables \DLASFD{} (\S\ref{sec:algorithm}) while disabling all runtime optimizations of \S\ref{sec:runtime} (112.5~min on 550B).
\end{itemize}
We define algorithmic speedup as $\text{Full-Param Baseline} \div \text{Sync Active-Core}$ and system speedup as $\text{Sync Active-Core} \div \text{FisherAcc}$.

\subsection{End-to-End Performance and Two-Axis Speedup Attribution}
\label{sec:eval_e2e}

Table~\ref{tab:e2e} reports end-to-end solve times, algorithm/system speedup attribution, and peak device HBM across all five architectures.

\begin{table}[t]
  \centering
  \caption{Five-scale end-to-end solve time (minutes), algorithm vs.\ system speedup attribution, and peak per-NPU HBM.}
  \label{tab:e2e}
  \footnotesize
  \setlength{\tabcolsep}{3.2pt}
  \resizebox{\linewidth}{!}{%
  \begin{tabular}{@{}l c c c c c c c@{}}
    \toprule
    \textbf{Model \& NPUs} &
    \textbf{Naive$\downarrow$} &
    \textbf{Full-Param$\downarrow$} &
    \textbf{Sync AC$\downarrow$} &
    \textbf{FisherAcc Full$\downarrow$} &
    \textbf{Alg.$\uparrow$} &
    \textbf{Sys.$\uparrow$} &
    \textbf{Peak HBM$\downarrow$} \\
    & & & & \scriptsize\textit{(Total NPU$\cdot$h$\downarrow$)} & \scriptsize\textit{(\S\ref{sec:algorithm})} & \scriptsize\textit{(\S\ref{sec:runtime})} & \\
    \midrule
    \textbf{Qwen3-0.6B} \scriptsize(8 NPUs) & 54.2~min$^a$ & 10.1~min$^a$ & 2.15~min & \textbf{1.48~min} \scriptsize(0.20) & 4.7$\times$ & 1.45$\times$ & 26.0~GiB \\
    \textbf{Qwen3-8B} \scriptsize(8 NPUs) & 156--180~min & 19.9~min$^b$ & 7.50~min & \textbf{3.90~min} \scriptsize(0.52) & 2.7$\times$ & 1.92$\times$ & 58.5~GiB \\
    \textbf{Qwen3.5-35B-A3B} \scriptsize(8 NPUs, 1-NVMe) & 28.2~h$^a$ & 197~min & 55.9~min & \textbf{11.6~min} \scriptsize(1.54) & 3.5$\times$ & 4.8$\times$ & 52.9~GiB \\
    \textbf{DeepSeek-V4.0-Flash} \scriptsize(32 NPUs) & OOM & $\approx$5.7~h$^c$ \scriptsize\textit{(est.)} & 59.3~min & \textbf{7.85~min} \scriptsize(4.19) & $\approx$5.8$\times$ & 7.6$\times$ & 37.3~GiB \\
    \textbf{DeepSeek-V4.1-Flash} \scriptsize(32 NPUs) & OOM & $\approx$8.5~h$^c$ \scriptsize\textit{(est.)} & 112.5~min & \textbf{18.1~min} \scriptsize(9.65) & $\approx$4.5$\times$ & \textbf{6.2$\times$} & 49.5~GiB \\
    \quad\scriptsize\textit{(32-NPU Subset / 64-NPU Full)} & & & & \scriptsize\textit{(17.2~min / 14.0~min)} & & \scriptsize\textit{(Subset 6.5$\times$)} & \\
    \bottomrule
  \end{tabular}%
  }
  \vspace{3pt}
  \begin{minipage}{\linewidth}
    \footnotesize
    \textit{Notes:} $^a$ 0.6B (4-NPU measured 108.3 / 20.1~min) and 35B (16-NPU converged 14.1~h) scaled linearly by NPU count to 8~NPUs. $^b$ 8B full-parameter baseline measured at 8 steps; 35B full-parameter baseline measured at 4 steps. $^c$ 284B and 550B compute lower bounds equal 10$\times$ measured single-step analytical FVP (34.2 and 50.8~min), excluding external-memory re-orthogonalization I/O.
  \end{minipage}
\end{table}

Two main findings emerge from Table~\ref{tab:e2e}:
\begin{enumerate}
  \item \textbf{Minute-scale turnaround across all five scales:} Relative to the Naive Baseline, FisherAcc delivers 36.6$\times$--145$\times$ speedups on 0.6B--35B models; previously OOM 284B and 550B models finish in 7.85 and 18.1 minutes on 32~NPUs (17.2~min for 550B Subset; 14.0~min for 64-NPU Full). Across nearly three orders of magnitude in parameter count, total compute rises only from 0.20 to 9.65~NPU$\cdot$h, driven by sparser MoE activation ratios and active-core shrinkage (23.3\% down to 1.3\%).
  \item \textbf{Sharp system speedup inflection beyond the HBM wall:} Algorithmic reduction (\S\ref{sec:algorithm}) contributes a steady 2.7$\times$--5.8$\times$ workload cut across all five models. In contrast, system runtime speedups (\S\ref{sec:runtime}) exhibit a clear phase transition at the 64~GiB single-NPU HBM boundary: in-HBM dense models (0.6B/8B) gain 1.45$\times$--1.92$\times$ primarily from autograd removal and fused kernels, whereas out-of-HBM sparse MoEs (35B/284B/550B) achieve 4.8$\times$--7.6$\times$ runtime speedups.
\end{enumerate}

\subsection{Performance Attribution Breakdown at 550B}
\label{sec:eval_breakdown}

On 32-NPU 550B, \DLASFD{} first compresses the 10-step full-parameter compute lower bound ($\approx$508~min) to 112.5~min while eliminating multi-terabyte basis OOM. Building on that synchronous baseline, the runtime reduces full solve time from 112.5 to 18.1~min (6.2$\times$; Figure~\ref{fig:breakdown_scaling}a) through three cumulative tiers:

\begin{figure}[t]
  \centering
  \includegraphics[width=\linewidth]{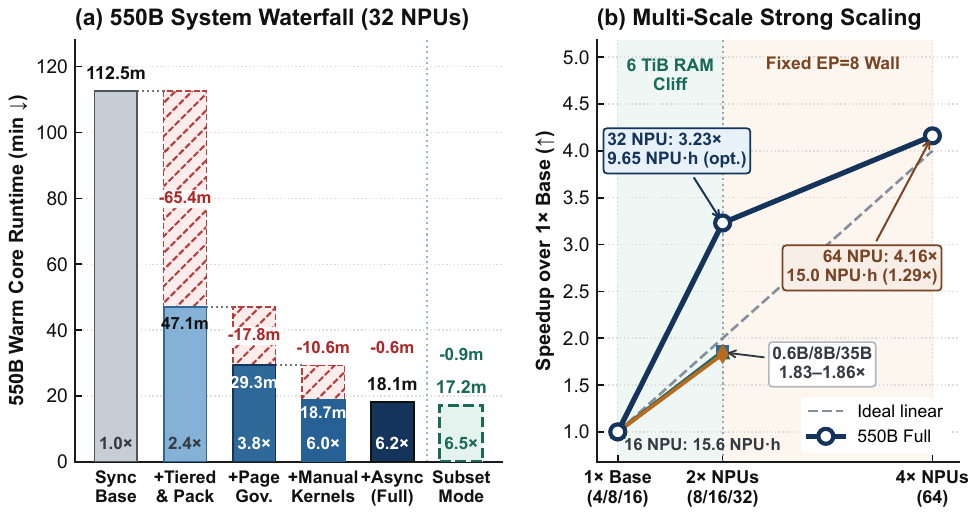}
  \caption{550B system optimization breakdown and cross-scale strong scaling. (a)~Cumulative runtime reduction on 32-NPU 550B from the synchronous active-core baseline (112.5~min) to Full (18.1~min) and Subset (17.2~min). (b)~Strong-scaling curves across four model scales highlighting the two physical memory regimes on 550B.}
  \label{fig:breakdown_scaling}
\end{figure}

\begin{enumerate}
  \item \textbf{Tiered storage, padding-free packing, and async prefetch (112.5 $\to$ 47.1~min, $-$65.4~min):} Eliminates synchronous cold-weight swaps, cross-layer transfer idle waits, and MoE padding waste.
  \item \textbf{Host \texttt{MAP\_PRIVATE} page-table governance and cache refactor (47.1 $\to$ 29.3~min, $-$17.8~min):} Eliminates synchronous \texttt{kcompactd} compaction stalls and unlocks full-RAM residency for coarse-set boundary activations and contiguous disk reads. Together, these first two data-movement and memory-governance tiers remove 88\% of total runtime overhead (83.2 of 94.4~min).
  \item \textbf{Autograd-free manual runner, on-chip fused kernels, and dual-slot cross-layer overlap (29.3 $\to$ 18.7 $\to$ 18.1~min, Full):} Eliminates HBM write amplification (1.7$\times$--2.1$\times$ per-kernel speedups) and remaining pipeline bubbles via explicit manual execution, on-chip fused kernels, and dual-slot cross-layer reduction.
\end{enumerate}

\paragraph{Stage breakdown and dual-mode persistence.}
In the 18.1~min full run (Figure~\ref{fig:e2e}b), although the active core comprises only 1.3\% of the backbone, the 5-pass Stage~2 search still takes 296.8~s, directly reflecting the computational weight of intact full-depth activation backpropagation $dX$. In Stage~4's non-write body (298.2~s, including 280.1~s for the 40-layer loop), exposed microbatch H2D and cold-weight disk read waits total just 1.4~s, achieving 90.5\% effective compute--communication utilization. For persistence, Full mode writes 3.3~TB in 103.4~s (99.4~s write at 8.30~GB/s/node). Subset mode trims disk output to 49.5~GB (1.94~s write time, a 53.3$\times$ persistence speedup) and frees $\sim$400~GB/node of routed intermediate buffers, reducing end-to-end solve time to 17.2~min.

\subsection{Multi-NPU Strong Scaling and Resource Efficiency}
\label{sec:eval_scaling}

Small and medium models sustain 91\%--93\% strong-scaling efficiency across doubled NPU counts (0.6B 4$\to$8 NPUs: 1.86$\times$; 8B 4$\to$8 NPUs: 1.85$\times$; 35B 8$\to$16 NPUs: 1.83$\times$). Under fixed \texttt{EP=8}, scaling 550B from 16 to 64 NPUs exposes two distinct physical memory regimes (Figure~\ref{fig:breakdown_scaling}b, Table~\ref{tab:scaling}).

\begin{table}[t]
  \centering
  \caption{DeepSeek-V4.1-Flash 550B strong scaling and host memory residency across 16$\to$32$\to$64 NPUs (Full output, fixed \texttt{EP=8}).}
  \label{tab:scaling}
  \scriptsize
  \setlength{\tabcolsep}{3pt}
  \begin{tabularx}{\linewidth}{@{} >{\raggedright\arraybackslash}p{1.95cm} c c >{\centering\arraybackslash}p{1.55cm} c >{\centering\arraybackslash}p{1.25cm} >{\raggedright\arraybackslash}X @{}}
    \toprule
    \textbf{Cluster Config} & \shortstack{\textbf{Full}\\\textbf{Time$\downarrow$}} & \textbf{NPU$\cdot$h$\downarrow$} & \shortstack{\textbf{Speedup /}\\\textbf{Eff.$\uparrow$}} & \shortstack{\textbf{Routed}\\\textbf{in RAM}} & \shortstack{\textbf{Shards $\widetilde{W}$}\\\textbf{RAM Hit}} & \textbf{Dominant Physical Regime} \\
    \midrule
    \textbf{2 nodes, 16 NPUs}\newline (\texttt{DP=2}) & 58.4~min & 15.6 & 1.00$\times$ / base & 0 / 40L & 23 / 84\newline (27\%) & Capacity-spill regime: 3~TiB total RAM insufficient; 73\% lifting shards spill and reload \\
    \addlinespace[3pt]
    \textbf{4 nodes, 32 NPUs}\newline (\texttt{DP=4}) & \textbf{18.1~min} & \shortstack{\textbf{9.65}\\\textit{(opt.)}} & 3.23$\times$ / 162\% & 20 / 40L & 83 / 84\newline (99\%) & Capacity-cliff crossing: clears 6~TiB threshold; 90.5\% comp--comm util., cost-optimal \\
    \addlinespace[3pt]
    \textbf{8 nodes, 64 NPUs}\newline (\texttt{DP=8}) & \textbf{14.0~min} & 15.0 & 4.16$\times$ / 104\%\newline\textit{(32$\to$64: 1.29$\times$)} & 25 / 40L & 84 / 84\newline (100\%) & Fixed-\texttt{EP=8} replication wall: 93\% pure compute eff.\ (1.86$\times$), bounded by cold reads \& barriers \\
    \bottomrule
  \end{tabularx}
\end{table}

\begin{itemize}
  \item \textbf{16 $\to$ 32 NPUs superlinear speedup (3.23$\times$, 38\% lower NPU-hours):} Under fixed \texttt{EP=8}, every node maintains a full replica of routed weights. A 2-node 16-NPU cluster (3~TiB total RAM) cannot absorb the working set, forcing 73\% of lifting shards to spill to NVMe and reload prior to global synthesis. Doubling to 4 nodes (6~TiB total RAM) crosses the capacity cliff, keeping half of all cold routed weights and 99\% of lifting shards resident in RAM and achieving minimum cost at 9.65~NPU$\cdot$h.
  \item \textbf{32 $\to$ 64 NPUs replication wall (1.29$\times$):} At 64~NPUs, pure Stage~4 backward compute still scales at 1.86$\times$ (93\% efficiency). End-to-end scaling is capped because keeping \texttt{EP=8} forces all 8 nodes to repeat local NVMe cold-weight reads independently, while halving per-NPU microbatches amplifies cross-node barrier synchronization and routed-reduction overhead (Appendix~\ref{app:wallclock}). Overcoming the 64-NPU wall requires cross-node expert parallelism (\texttt{EP=16/32}) to shard per-node weight residency.
\end{itemize}

\subsection{Numerical Accuracy and Runtime Fidelity}
\label{sec:eval_acc}

We separately evaluate the algorithmic approximation accuracy of \DLASFD{} against full-parameter iterative baselines (\S\ref{sec:eval_alg}) and the numerical fidelity of the \S\ref{sec:runtime} runtime against its same-algorithm synchronous implementation (\S\ref{sec:eval_fid}). Subspace alignment is measured by the descending singular values of $\hat{U}_k^\top U_k^{\mathrm{ref}}$, i.e., principal-angle cosines $\cos\theta_1 \ge \cos\theta_2 \ge \cos\theta_3$.

\subsubsection{Algorithmic Approximation Accuracy and Constraint Ablations}
\label{sec:eval_alg}

Across all three models where full-parameter iterative baselines fit on a single node (Table~\ref{tab:alg_acc}), \DLASFD{} attains 0.995--0.999 leading-direction alignment: on 0.6B, all three modes closely track the 10-step FP32 full-parameter reference; on 8B, the top three Rayleigh quotients capture 99.9\%, 99.7\%, and 92.0\% of reference energy. On 35B, 4-step full-parameter block Lanczos takes 197~min yet leaves Mode~3 unconverged (residual 0.124), stalling in a suboptimal direction. Here the full-operator 3-mode Rayleigh trace is more discriminative. Full 40-layer active-core \DLASFD{} with refinement (79.2~min synchronous) aligns closely on Modes~1--2 (0.9992 / 0.9668) while finding a higher-energy true Mode~3 (3-mode Rayleigh trace 281,654 vs.\ 272,343 for the 197~min reference). That higher-energy direction explains its small cosine ($\cos\theta_3 = 0.1088$) against the unconverged reference third vector. The default \texttt{L12--L39} configuration prunes the first 12 layers per the back-heavy GDN profile (Appendix~\ref{app:spectral}), capturing 0.9949 leading alignment and over 90\% of the 3-mode trace in 11.6~min (1-NVMe). Full 40-layer active-core coverage finishes in 11.1~min (3-NVMe), or 29.5~min with $b{=}12$ filtering and 51.7~min for strict-FP32 refinement (vs.\ 79.2~min synchronous).

\begin{table}[t]
  \centering
  \caption{Algorithmic approximation accuracy of \DLASFD{} vs.\ full-parameter iterative baselines on 0.6B, 8B, and 35B.}
  \label{tab:alg_acc}
  \footnotesize
  \setlength{\tabcolsep}{3.5pt}
  \begin{tabularx}{\linewidth}{@{} >{\raggedright\arraybackslash}p{4.3cm} c c c >{\raggedright\arraybackslash}X @{}}
    \toprule
    \textbf{Model \& Algorithm Config} & \shortstack{$\cos\theta_1$\\(best)} & $\cos\theta_2$ & \shortstack{$\cos\theta_3$\\(worst)} & \textbf{Full-Operator Rayleigh Energy Comparison} \\
    \midrule
    \textbf{0.6B} \DLASFD{} \scriptsize\textit{(vs.\ 10-step FP32 full)} & 0.9978 & 0.9961 & 0.9814 & High alignment across all three principal modes \\
    \addlinespace[2pt]
    \textbf{8B} \DLASFD{} \scriptsize\textit{(vs.\ 8-step full, response space)} & 0.9978 & 0.9972 & 0.8275 & Top-3 Rayleigh quotients capture 99.9\% / 99.7\% / 92.0\% of ref.\ ($\hat{u}_1$ cos 0.9976) \\
    \addlinespace[2pt]
    \textbf{35B} 4-step full block Lanczos (ref., 197~min) & 1.0000 & 1.0000 & 1.0000 & 3-mode trace = 272,343 \scriptsize\textit{(Mode~3 unconverged, res.\ 0.124)} \\
    \addlinespace[2pt]
    \textbf{35B} Active core L12--L39 \scriptsize\textit{(default, 11.6m)} & 0.9949 & 0.8713 & 0.7876 & 3-mode trace $\approx$ 255,100 \\
    \addlinespace[2pt]
    \textbf{35B} Active core full 40L + refine \scriptsize\textit{(sync 79.2m $\to$ 51.7m)} & \textbf{0.9992} & \textbf{0.9668} & 0.1088$^*$ & \textbf{3-mode trace = 281,654 (+3.4\%)} \scriptsize\textit{(surpasses 197m ref.)} \\
    \bottomrule
  \end{tabularx}
  \vspace{3pt}
  \begin{minipage}{\linewidth}
    \footnotesize
    $^*$ The 35B 4-step full-parameter reference has not converged on Mode~3 (residual 0.124); full 40-layer \DLASFD{} recovers a higher-energy true principal direction on Mode~3 (trace 281,654 $>$ 272,343), causing divergence from the unconverged third reference vector.
  \end{minipage}
\end{table}

Because full-parameter baselines OOM at 550B, Figure~\ref{fig:fidelity}b (left) uses full-depth \DLASFD{} (40 layers, 5-pass \AutoCheb{}, 112.5~min synchronous) as reference to ablate two algorithmic constraints. Truncating the active core to shallow layers L0--L7 demonstrates \emph{monopole masking}: the global leading cosine still appears high at 0.9993, yet deep layers L8--L39 and 384E routed experts drop to 0.8213 and 0.8646. Replacing 5-pass \AutoCheb{} with 4-pass block Lanczos fails to escape entry polarization, dropping 384E routed-expert alignment to 0.6503. Both ablations show that strongly polarized MoEs require full-depth coverage and per-module fidelity checks rather than relying solely on global cosine.

\subsubsection{Runtime Numerical Fidelity and Precision Boundaries}
\label{sec:eval_fid}

\begin{figure}[t]
  \centering
  \includegraphics[width=\linewidth]{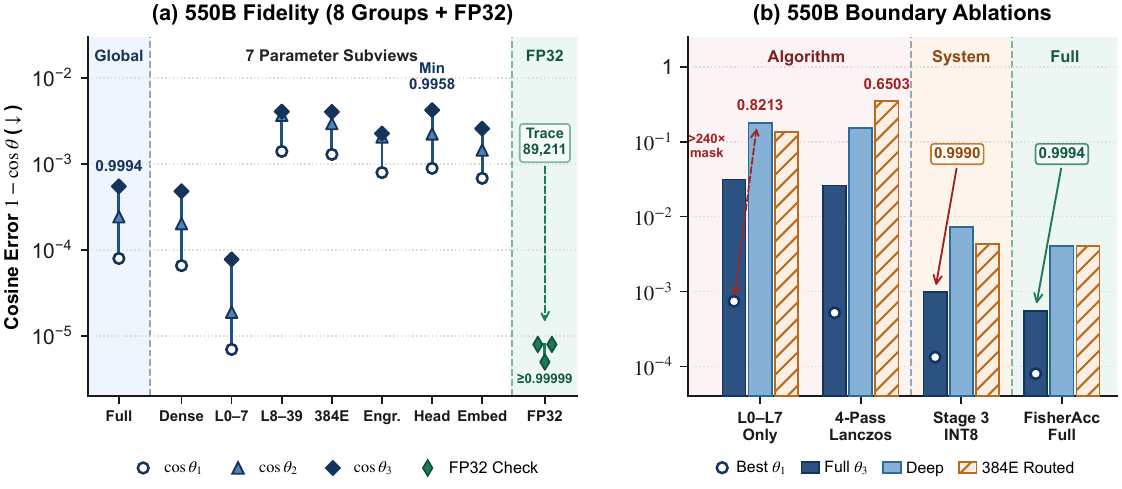}
  \caption{Full 748.8B-parameter runtime fidelity and algorithm/system boundary ablations at 550B (y-axis shows log cosine error $1-\cos\theta$, lower is better). (a)~Distributed FP64 cosine error across the full model and seven parameter subviews, plus independent pure-FP32 posterior verification. (b)~Algorithm boundary ablations (active-core truncation and block Lanczos substitution, left) and system precision boundary ablation (reusing the Stage~2 INT8 routing cache in Stage~3, right).}
  \label{fig:fidelity}
\end{figure}

Holding the algorithm fixed, the runtime optimizations of \S\ref{sec:runtime} introduce negligible drift across all five models: on 0.6B--35B, minimum full-parameter principal-angle cosines against same-algorithm synchronous implementations reach 0.9996--0.999998, and on 284B full-43L dual eigenvalues agree within 0.05\%. On 550B (all 748.8B parameters), Full output achieves a distributed FP64 minimum principal-angle cosine of 0.9994 ($[0.999920, 0.999756, 0.999448]$) against the 112.5~min synchronous reference; all seven independently re-orthogonalized parameter subviews exceed 0.9957, and global orthonormality residual is $3.2\times 10^{-8}$. In independent posterior pure-FP32 raw-operator verification, the captured 3-mode Ky~Fan trace (89,211) slightly exceeds the synchronous reference (89,046) with $|\diag(P_{\mathrm{rot}})| \ge 0.99999$ (Figure~\ref{fig:fidelity}a; Appendix~\ref{app:fidelity}).

Mixed-precision boundary testing (Figure~\ref{fig:fidelity}b, right) further shows that reusing Stage~2's INT8 routing cache in Stage~3 instead of recomputing at full fidelity pulls the global minimum cosine down to 0.9990. Together with disabling implicit \texttt{HF32} (\S\ref{sec:sys_storage}), these tests delineate the safe precision boundary for extreme-scale MoE execution.

\subsection{Downstream Application: Closed-Loop \StratEdit{} Validation}
\label{sec:eval_stratedit}

To confirm that accelerated outputs drop in directly for the synchronous reference, we plug 550B FisherAcc outputs (18.1~min Full and 17.2~min Subset) into the RL-free static weight-editing framework \StratEdit{} \citep{lin2026stratedit} and compare against the 112.5~min synchronous baseline across 1,023 paired samples spanning four benchmarks: American Invitational Mathematics Examination 2024 (AIME24), Graduate-Level Google-Proof Q\&A Diamond (GPQA-Diamond), HumanEval+, and Instruction-Following Evaluation (IFEval; details in Appendix~\ref{app:stratedit}). Aggregate accuracies of Full (86.8\%) and Subset (88.3\%) show no statistically significant difference from the synchronous reference (87.8\%; paired permutation $p = 0.173$ and $0.795$), with full-vocabulary policy Kullback--Leibler (KL) divergences of just 0.0020 and 0.0048~nats/tok.

Downstream results show that effective weight edits concentrate within the dense core, supporting Subset persistence: 49.5~GB of disk-persisted dense-core eigenvectors suffice to drive downstream editing without retaining terabyte-scale routed shards. Combined with downstream layer-wise sparse filtering, deployable weight patches shrink further to tens of gigabytes \citep{lin2026stratedit}, enabling multi-round configuration sweeps and full-benchmark validation on 284B and 550B models within a single day.

\subsection{Applicability Boundaries and Limitations}
\label{sec:eval_limits}

For new architectures with unknown depth-wise energy distributions, active-core selection should default to full-depth shared non-routed parameters and prune layers only after lightweight spectral profiling verifies a low-energy dead zone. Extending the framework to higher target ranks (e.g., $k=16$ or $32$) or general corpora lacking a response-length prior requires widening the search block and increasing filtering steps accordingly. For cluster scaling beyond 64~NPUs, breaking the weight-replication wall requires cross-node expert parallelism (\texttt{EP=16/32}). Finally, while all experiments run on Ascend~910B clusters, the \DLASFD{} algorithm, four-tier storage placement, five-track asynchronous pipeline, and Linux \texttt{MAP\_PRIVATE} page-table governance are hardware-agnostic; running on GPU clusters requires replacing the Ascend~C fused kernels with CUDA or Triton equivalents.
\FloatBarrier

%% file: sections/07_related.tex
\section{Related Work}
\label{sec:related}

Table~\ref{tab:related} compares FisherAcc against representative second-order eigensolvers, structured curvature/attribution systems, and distributed offloading frameworks across algorithmic objectives and runtime capabilities.

\begin{table}[t]
  \centering
  \caption{Capability comparison of FisherAcc against representative second-order curvature libraries and distributed offloading systems.}
  \label{tab:related}
  \scriptsize
  \setlength{\tabcolsep}{2.6pt}
  \begin{tabularx}{\linewidth}{@{} >{\raggedright\arraybackslash}X c c c c c c c @{}}
    \toprule
    \textbf{Paradigm \& Representative Works} &
    \shortstack{\textbf{Cross-}\\\textbf{Layer}} &
    \shortstack{\textbf{550B $dW$}\\\textbf{Passes$\downarrow$}} &
    \shortstack{\textbf{Iter.\ Basis}\\\textbf{Space$\downarrow$}} &
    \shortstack{\textbf{Static}\\\textbf{Reuse}} &
    \shortstack{\textbf{No $m$-Way}\\\textbf{HBM Amp.}} &
    \shortstack{\textbf{NUMA}\\\textbf{Page Gov.}} &
    \shortstack{\textbf{Dual-Mode}\\\textbf{Output}} \\
    \midrule
    \textbf{Matrix-free curvature operators}\newline
    PyHessian \citep{yao2020pyhessian}, CurvLinOps \citep{dangel2025curvlinops} &
    \cmark & $O(10\text{--}20)$ & $O(K_{\mathrm{krylov}} d)$ & \xmark & \xmark & \xmark & \xmark \\
    \addlinespace[4pt]
    \textbf{Structured second-order \& attribution}\newline
    EK-FAC \citep{george2018ekfac,grosse2023influence}, LoGra \citep{choe2024logra}, SOAP \citep{vyas2025soap}, Asteria \citep{lu2026asteria} &
    \shortstack{\xmark\\\textit{(layer-wise)}} & N/A & \shortstack{Per-layer\\factors} & N/A & \xmark & \xmark & N/A \\
    \addlinespace[4pt]
    \textbf{Distributed parallelism \& offloading}\newline
    ZeRO-Infinity \citep{rajbhandari2021zeroinfinity}, SuperOffload \citep{lian2025superoffload}, veScale-FSDP \citep{wang2026vescale}, MoE-APEX \citep{tang2026moeapex}, DirectKV \citep{luo2026directkv} &
    \cmark$^a$ & $O(10\text{--}20)^a$ & $O(K_{\mathrm{krylov}} d)^a$ & \xmark & \xmark & \xmark & \xmark \\
    \addlinespace[4pt]
    \textbf{FisherAcc (ours)} &
    \textbf{\cmark} & \textbf{1 pass} & $\bm{O(b|S|{+}Nr)}$ & \textbf{\cmark} & \textbf{\cmark} & \textbf{\cmark} & \textbf{\cmark} \\
    \bottomrule
  \end{tabularx}
  \vspace{3pt}
  \begin{minipage}{\linewidth}
    \footnotesize
    $^a$ Assumes adapting a general-purpose offloading framework to run matrix-free full-parameter block iteration; N/A indicates methods that do not target full-parameter cross-layer principal eigenspaces.
  \end{minipage}
\end{table}

\paragraph{Matrix-free curvature computation and randomized spectral decomposition.}
Hessian-Free optimization \citep{martens2010hessian}, PyHessian \citep{yao2020pyhessian}, CurvLinOps \citep{dangel2025curvlinops}, and randomized subspace iteration \citep{halko2011finding} treat curvature matrices as general black-box symmetric operators. They neither exploit the extreme tall-and-thin low-rank structure of the empirical Fisher ($d \gg N$) nor shared active-core energy concentration, forcing repeated full-parameter sweeps and exhausting host memory at half-trillion scale. FisherAcc preserves the exact full-parameter cross-layer objective while eliminating repeated full-parameter weight-gradient sweeps via active-core search and single-pass dual lifting.

\paragraph{Structured second-order optimization and data attribution systems.}
K-FAC \citep{martens2015kfac}, EK-FAC \citep{george2018ekfac,grosse2023influence}, Shampoo \citep{gupta2018shampoo}, and recent LLM-scale extensions including LoGra \citep{choe2024logra}, SOAP \citep{vyas2025soap}, and the runtime system Asteria \citep{lu2026asteria} substantially lower the memory footprint of preconditioned updates and influence estimation. However, their layer-wise block-diagonal or Kronecker factorizations sever cross-layer coupling and cannot replace full-parameter principal eigenspace decomposition.

\paragraph{Distributed execution, memory offloading, and OS virtual memory management.}
Megatron-LM \citep{shoeybi2019megatron}, ZeRO-Infinity \citep{rajbhandari2021zeroinfinity}, DeepSpeed-MoE \citep{rajbhandari2022deepspeedmoe}, and next-generation offloading systems such as SuperOffload \citep{lian2025superoffload}, veScale-FSDP \citep{wang2026vescale}, MoE-APEX \citep{tang2026moeapex}, and DirectKV \citep{luo2026directkv} target single-direction dynamic training gradients or inference KV caches. MegaBlocks \citep{gale2023megablocks}, DualPipe \citep{deepseek2024v3}, and FlashAttention-3 \citep{shah2024flashattention3} optimize grouped MoE computation and forward--backward overlap. At the OS layer, \texttt{bpf\_fault} \citep{zussman2026bpffault} customizes page-fault handling via kernel eBPF for memory-intensive AI workloads. Distinct from dynamic single-direction training or inference systems, FisherAcc is specifically co-designed for weight-frozen, concurrent multi-direction outer products and globally calibrated persistence. It unifies on-chip fused kernels, five-track asynchronous pipelining, dual-mode persistence, and zero-kernel-modification user-space \texttt{MAP\_PRIVATE} page-table governance.

%% file: sections/08_conclusion.tex
\section{Conclusion}
\label{sec:conclusion}

We presented \textbf{FisherAcc}, an algorithm--system co-design framework for computing full-parameter empirical Fisher principal eigenspaces of large language models. Algorithmically, \DLASFD{} exploits low-rank primal--dual structure and shared-parameter spectral concentration to compress full-parameter weight-gradient backpropagation down to a single pass, while MoE split-rank two-step re-orthogonalization cuts routed-expert lifting cost by 40\%. At the system level, organizing storage tiering, on-chip fused outer products, asynchronous cross-layer execution, and user-space \texttt{MAP\_PRIVATE} reclamation around this single streaming pass eliminates out-of-HBM memory amplification and OS compaction stalls. Across five heterogeneous architectures from 0.6B to 550B on Ascend~910B clusters, FisherAcc completes full-parameter eigenspace decomposition in 1.48--18.1 minutes. On 32~NPUs, 550B finishes in 18.1 minutes (6.2$\times$ faster than the synchronous active-core baseline, with a full-parameter FP64 minimum principal-angle cosine of 0.9994), bringing half-trillion-scale second-order geometry into same-day multi-round development loops. Future extensions to cross-node expert parallelism and automatic planning for higher target ranks can push this co-design paradigm to even larger scales.

%% file: sections/A_algorithm.tex
\section{Algorithm Pseudocode and Hyperparameters}
\label{app:algorithm}

\subsection{Hardware-Agnostic \DLASFD{} Pseudocode}
\label{app:alg_pseudo}

Algorithm~1 presents the hardware- and framework-agnostic specification of \DLASFD{} (using 1-based indexing throughout) for the \AutoCheb{} and MoE split-rank path.

\begin{center}
\footnotesize
\begin{tabularx}{\linewidth}{@{}X@{}}
\toprule
\textbf{Algorithm 1:} \textsc{FisherAcc}-\DLASFD{} (Hardware-Agnostic, \AutoCheb{} + Split-Rank Path) \\
\midrule
\textbf{Input:} Frozen model $\theta \in \R^d$; corpus $\mathcal{D} = \{(x_q, y_{q,s})\}$ ($N = N_q \times K$ trajectories); frozen prompt weights $\{w_q\}$; active-core coordinate set $S$; output projection set $J$ (\text{Full}: all parameters $\mid$ \text{Subset}: dense core $D$); target rank $k$; coarse trajectories/prompt $K'$; search width $b$; lifting rank $r$; routed rank $r_{\mathrm{routed}}$ ($k \le r_{\mathrm{routed}} \le r$); compensation factor $\alpha \ge 1$. \\
\textbf{Output:} Globally calibrated top-$k$ eigenvectors restricted to $J$, $P_J \hat{U}_k$, and projected Gram eigenvalues $\diag(\Lambda_k)$. \\[4pt]
\textbf{1. Stage 1 (Frozen-operator linearization \& sparse support construction):} \\
\quad Sample $K'$ trajectories per prompt without replacement to form coarse index set $I_c$ ($N_q K'$ total). \\
\quad Run 1 deterministic forward pass to lock all routing and sparse-attention paths, inducing linear gradient operator $G \in \R^{d\times N}$. \\
\quad If sparse conditional memory tables exist, extract the unique hit-row support $\Omega$ on $\mathcal{D}$ (unhit rows have zero gradient; Proposition~\ref{prop:engram}). \\[4pt]
\textbf{2. Stage 2 (5-pass adaptive shifted polynomial filtering \AutoCheb{} on active core $S$):} \\
\quad Form $b$-column seed: first 2 columns are within-prompt centered response length $T$ and $\log T$; remaining $b-2$ columns are within-prompt centered standard Gaussians; weight by $\sqrt{w_q / (N_q K')}$ to obtain $Z_0 \in \R^{(N_q K')\times b}$. \\
\quad Keep full-depth activation gradients $dX = DW^\top$ across all layers; accumulate weight gradients $dW = X^\top D$ \emph{only} on active core $S$: \\
\quad $Q_0 \gets \orth(G_{S,c} Z_0)$ \hfill \textit{(Pass~B, pass 1)} \\
\quad \textbf{for} $t \in \{1, 2\}$ \textbf{do} \\
\qquad $C_t \gets G_{S,c}^\top Q_{t-1}$ \hfill \textit{(Pass~A, passes 2, 4)} \\
\qquad $e_t \gets \operatorname{eigvals\_desc}(C_t^\top C_t)$ \hfill \textit{(descending Ritz eigenvalues, 1-based)} \\
\qquad $\mu_t \gets e_1[5]$ \textbf{if} $t=1$ \textbf{else} $0.9 \cdot e_2[b]$ \hfill \textit{(adaptive spectral shift)} \\
\qquad $Q_t \gets \orth(G_{S,c} C_t - \mu_t Q_{t-1})$ \hfill \textit{(Pass~B, passes 3, 5)} \\[4pt]
\textbf{3. Stage 3 (Full-sample dual alignment):} \\
\quad Run 1 active-core Pass~A on all $N$ trajectories: $C \gets G_S^\top Q_2 \in \R^{N\times b}$. \\
\quad Compute thin SVD of $C$; set $\hat{V}_r \in \R^{N\times r}$ to its leading $r$ left singular vectors. \\[4pt]
\textbf{4. Stage 4 (Single-pass full-parameter lifting \& true-metric re-orthogonalization):} \\
\quad Initialize global Gram matrix $M \gets \mathbf{0}_{r\times r}$. \\
\quad \textbf{for} each parameter shard $i$ in the full model (exactly 1 full-parameter $dW$ backward pass) \textbf{do} \\
\qquad \textbf{if} $i$ belongs to routed experts or sparse memory support $\Omega$ \textbf{then} $\widetilde{W}_i \gets [G_i \hat{V}_{1:r_{\mathrm{routed}}},\; \mathbf{0}_{r - r_{\mathrm{routed}}}]$ \\
\qquad \textbf{else} (dense parameters) $\widetilde{W}_i \gets G_i \hat{V}_{1:r}$ \\
\qquad $M \gets M + \widetilde{W}_i^\top \widetilde{W}_i$ \hfill \textit{(true global Gram accumulation)} \\
\qquad Retain $\widetilde{W}_i$ if $i \in J$; otherwise discard $\widetilde{W}_i$ \hfill \textit{(Full/Subset decoupling)} \\
\quad Copy $M_c \gets M$; scale $M_c[(r_{\mathrm{routed}}+1):r,\, (r_{\mathrm{routed}}+1):r] \gets \alpha \cdot M_c[(r_{\mathrm{routed}}+1):r,\, (r_{\mathrm{routed}}+1):r]$; extract top-$k$ orthonormal eigenvectors $Z_* \in \R^{r\times k}$. \\
\quad Revert scaling and solve $Z_*^\top M Z_* = R_* \Lambda_k R_*^\top$ on true metric $M$; set $C_{\mathrm{lift}} \gets Z_* R_* \Lambda_k^{-1/2}$. \\
\quad For all $i \in J$, synthesize globally orthonormal shard: $(P_J \hat{U}_k)_i \gets \widetilde{W}_i C_{\mathrm{lift}}$. \\[4pt]
\textbf{return} $(P_J \hat{U}_k,\; \diag(\Lambda_k))$ \\
\bottomrule
\end{tabularx}
\end{center}

\noindent\textit{Instantiation.} At 550B, Algorithm~1 uses $N_q=512$, $K=8$, $K'=3$, $k=3$, $b=8$, $r=5$, $r_{\mathrm{routed}}=3$, and compensation factor $\alpha=1.11$ (the same $\alpha=1.11$ and $5/3$ split rank are used for 35B and 284B). In the uniform-rank case ($r = r_{\mathrm{routed}} = k$), the compensated copy $M_c$ is skipped and a single eigendecomposition is performed directly on $M$.

\subsection{Algorithm Hyperparameters Across Five Model Scales}
\label{app:alg_cfg}

Dense models use uniform prompt weights $w_q \equiv 1$. For the three MoE models, per-prompt squared gradient norms $\hat{s}_q$ are estimated offline once using an 8-way Rademacher probe and capped at the 85th percentile $s_{85}$ via $w_q = \min(1, s_{85}/\hat{s}_q)$, then frozen and reused across runs on the same corpus. Table~\ref{tab:alg_cfg} summarizes the pure algorithmic hyperparameters (system precision and runtime settings appear in Appendix~\ref{app:sys_cfg}).

\begin{table}[ht]
  \centering
  \caption{Pure algorithmic hyperparameter configurations across all five evaluated models.}
  \label{tab:alg_cfg}
  \scriptsize
  \setlength{\tabcolsep}{3pt}
  \begin{tabularx}{\linewidth}{@{} >{\raggedright\arraybackslash}p{2.0cm} c >{\raggedright\arraybackslash}X >{\centering\arraybackslash}p{1.6cm} >{\raggedright\arraybackslash}p{1.75cm} c @{}}
    \toprule
    \textbf{Model} & \shortstack{\textbf{Active}\\\textbf{Core}} & \textbf{Active-Core Composition} & \shortstack{\textbf{Coarse}\\\textbf{($K'$ / Policy)}} & \textbf{Search Kernel} & \shortstack{\textbf{Lifting}\\\textbf{Rank}} \\
    \midrule
    \textbf{Qwen3-0.6B} & 15.8\% & High-curvature projections \& norms selected under 15\% budget via 64-prompt probe (log-len + Rademacher; excl.\ \texttt{lm\_head}) & $K'=4$\newline prefix w/o repl. & Block Lanczos\newline ($b{=}2$, 5 steps) & \shortstack{Uniform\\$r{=}3$} \\
    \addlinespace[3pt]
    \textbf{Qwen3-8B} & 23.3\% & \texttt{down}/\texttt{qkv}/\texttt{norms} of L0--L15 \& L35 plus \texttt{lm\_head} (skipping L16--L34 dead zone) & $K'=4$\newline length-stratified & Block Lanczos\newline ($b{=}2$, 4 steps) & \shortstack{Uniform\\$r{=}3$} \\
    \addlinespace[3pt]
    \textbf{Qwen3.5-35B-A3B} & 2.9\% & All non-routed parameters in back 28 layers (L12--L39) & $K'=3$\newline uniform w/o repl. & Block Lanczos\newline ($b{=}8$, 2 steps) & \shortstack{Split\\5 / 3} \\
    \addlinespace[3pt]
    \textbf{DeepSeek-V4.0-Flash} & 2.1\% & All non-routed parameters across all 43 layers (mHC, attn, shared experts, norms) & $K'=3$\newline uniform w/o repl. & Block Lanczos\newline ($b{=}8$, 2 steps) & \shortstack{Split\\5 / 3} \\
    \addlinespace[3pt]
    \textbf{DeepSeek-V4.1-Flash} & 1.3\% & All non-routed parameters across all 40 layers (mHC, CSA2, shared experts, Engram gates, norms; embed/\texttt{lm\_head} in lift only) & $K'=3$\newline prefix w/o repl. & 5-pass \AutoCheb{}\newline ($b{=}8$) & \shortstack{Split\\5 / 3} \\
    \bottomrule
  \end{tabularx}
\end{table}
\FloatBarrier

%% file: sections/B_proofs.tex
\section{Full Mathematical Proofs}
\label{app:proofs}

\noindent\textit{Notation.} Let $G \in \R^{d\times N}$, $F = GG^\top$, and $\mathcal{K} = G^\top G$. Let $P_S$ denote the coordinate selection operator onto active core $S$, so that $G_S = P_S G$, $F_S = G_S G_S^\top$, and $\mathcal{K}_S = G_S^\top G_S$. Denote the descending positive singular values and singular vectors of $G$ by $(\sigma_j^\star, u_j^\star, v_j^\star)$, with eigenvalues $\lambda_j^\star = (\sigma_j^\star)^2$.

\begin{proposition}[Uniform-rank dual lifting: global orthonormality, Rayleigh lower bound, conditional exact recovery, and one-step power contraction]
\label{prop:dual_lift}
Suppose $\hat{V}_r^\top \hat{V}_r = I_r$, $k \le r$, and $W = G \hat{V}_r$ has full column rank. Given the descending eigendecomposition $M_W = W^\top W = R \Lambda R^\top$, define $\hat{U}_r = W R \Lambda^{-1/2}$ and $\tilde{V}_r = \hat{V}_r R$, and let $\hat{U}_k$ and $\tilde{V}_k$ denote their respective leading $k$ columns. Then:
\begin{enumerate}
  \item $\hat{U}_r^\top \hat{U}_r = I_r$;
  \item $\hat{u}_j^\top F \hat{u}_j = \dfrac{\tilde{v}_j^\top \mathcal{K}^2 \tilde{v}_j}{\tilde{v}_j^\top \mathcal{K} \tilde{v}_j} \ge \Lambda_{jj}$ and $\sum_{j=1}^k \hat{u}_j^\top F \hat{u}_j \le \sum_{j=1}^k \lambda_j^\star$;
  \item If $\range(V_k^\star) \subseteq \range(\hat{V}_r)$ and $\lambda_k^\star > \lambda_{k+1}^\star$, then $\range(\hat{U}_k) = \range(U_k^\star)$. More generally, whenever $A = (V_k^\star)^\top \tilde{V}_k$ is invertible, single-pass lifting satisfies the one-step power contraction
  \[
    \tan\Theta_{\max}(\hat{U}_k, U_k^\star) \le \frac{\sigma_{k+1}^\star}{\sigma_k^\star}\,\tan\Theta_{\max}(\tilde{V}_k, V_k^\star).
  \]
\end{enumerate}
\end{proposition}

\begin{proof}
(1)~$\hat{U}_r^\top \hat{U}_r = \Lambda^{-1/2} R^\top M_W R \Lambda^{-1/2} = I_r$.

(2)~From $\hat{u}_j = \Lambda_{jj}^{-1/2} G \tilde{v}_j$, $\Lambda_{jj} = \tilde{v}_j^\top \mathcal{K} \tilde{v}_j$, and Cauchy--Schwarz, we obtain $(\tilde{v}_j^\top \mathcal{K} \tilde{v}_j)^2 \le \|\tilde{v}_j\|_2^2 \|\mathcal{K}\tilde{v}_j\|_2^2 = \tilde{v}_j^\top \mathcal{K}^2 \tilde{v}_j$; dividing both sides by $\Lambda_{jj}$ establishes the lower bound. The upper bound follows directly from the Ky~Fan variational principle.

(3)~If $\hat{V}_r Q = V_k^\star$, then $M_W Q = Q \Lambda_k^\star$, and for any unit vector $y \perp \range(Q)$ we have $y^\top M_W y \le \lambda_{k+1}^\star < \lambda_k^\star$. Hence $Q$ uniquely spans the leading $k$-dimensional eigenspace of $M_W$, yielding $\range(\hat{U}_k) = \range(G V_k^\star) = \range(U_k^\star)$. In the general case, complete $V_k^\star$ with an orthonormal complement $V_\perp$ (padding zero singular values on $\ker(G)$) and write $\tilde{V}_k = V_k^\star A + V_\perp B$. By the CS decomposition, $\tan\Theta_{\max}(\tilde{V}_k, V_k^\star) = \|B A^{-1}\|_2$. Left-multiplying by $G$ produces a column space equal to $\range(U_k^\star + U_\perp \Sigma_\perp B A^{-1} (\Sigma_k^\star)^{-1})$, whence
\[
  \tan\Theta_{\max}(\hat{U}_k, U_k^\star)
  = \big\|\Sigma_\perp B A^{-1} (\Sigma_k^\star)^{-1}\big\|_2
  \le \frac{\sigma_{k+1}^\star}{\sigma_k^\star}\,\|B A^{-1}\|_2. \qedhere
\]
\end{proof}

\renewcommand{\thecorollary}{1a}
\begin{corollary}[MoE split-rank lifting and true-Gram two-step re-orthogonalization, $k \le r_{\mathrm{routed}} < r$]
\label{cor:split_rank}
Write $\widetilde{W} = [G_D \hat{V}_r;\; G_E \hat{V}_{1:r_{\mathrm{routed}}}, \mathbf{0}] = W - \Delta W$ with true Gram matrix $M_{\widetilde{W}} = \widetilde{W}^\top \widetilde{W} \succ 0$. Let $Z_* \in \R^{r\times k}$ be the top-$k$ orthonormal eigenvectors of the compensated copy $M_c$ (obtained by scaling the lower-right $(r_{\mathrm{routed}}+1):r$ block of $M_{\widetilde{W}}$ by $\alpha \ge 1$). Solve the second eigendecomposition $Z_*^\top M_{\widetilde{W}} Z_* = R_* \Lambda_k R_*^\top$ on the true metric $M_{\widetilde{W}}$, and set $C_{\mathrm{lift}} = Z_* R_* \Lambda_k^{-1/2}$ and $\hat{U}_k = \widetilde{W} C_{\mathrm{lift}}$. Then:
\begin{enumerate}
  \item $\hat{U}_k^\top \hat{U}_k = I_k$ and the Ky~Fan variational upper bound holds;
  \item For fixed $C_{\mathrm{lift}}$, the truncation residual equals
  \[\|\hat{U}_k - W C_{\mathrm{lift}}\|_F = \|G_E \hat{V}_{(r_{\mathrm{routed}}+1):r} (C_{\mathrm{lift}})_{(r_{\mathrm{routed}}+1):r,:}\|_F;\]
  \item If $V_k^\star = \hat{V}_{1:r_{\mathrm{routed}}} Q_0$, let $Q = [Q_0; \mathbf{0}]$ and $Q_\perp$ be its orthonormal complement. Whenever the spectral gap $\delta = \lambda_k^\star - \|Q_\perp^\top M_c Q_\perp\|_2 > 0$, basis-selection error satisfies
  \[
    \sin\Theta_{\max}(Z_*, Q) \le \delta^{-1}\big\|\hat{V}_{(r_{\mathrm{routed}}+1):r}^\top G_E^\top G_E V_k^\star\big\|_2.
  \]
\end{enumerate}
\end{corollary}

\begin{proof}
(1)~$\hat{U}_k^\top \hat{U}_k = C_{\mathrm{lift}}^\top M_{\widetilde{W}} C_{\mathrm{lift}} = \Lambda_k^{-1/2} R_*^\top (Z_*^\top M_{\widetilde{W}} Z_*) R_* \Lambda_k^{-1/2} = I_k$.

(2)~Immediate because $\Delta W$ is nonzero only on the sparse rows and trailing $r - r_{\mathrm{routed}}$ columns.

(3)~Since $\Delta W Q = 0$, we have $Q^\top M_c Q = \Lambda_k^\star$, and Cauchy interlacing yields $\lambda_k(M_c) \ge \lambda_k^\star$. Using $(G_D^\top G_D + G_E^\top G_E) V_k^\star = V_k^\star \Lambda_k^\star$ together with $\hat{V}_{(r_{\mathrm{routed}}+1):r}^\top V_k^\star = 0$, the off-diagonal residual block has norm $\|Q_\perp^\top M_c Q\|_2 = \|\hat{V}_{(r_{\mathrm{routed}}+1):r}^\top G_E^\top G_E V_k^\star\|_2$. Applying the Davis--Kahan theorem completes the proof.
\end{proof}

\begin{proposition}[Active-core Rayleigh energy lower bound and dual L\"owner order]
\label{prop:active_core}
Let $\eta_j = \|P_S u_j^\star\|_2^2 > 0$ and $\bar{u}_{S,j} = P_S u_j^\star / \sqrt{\eta_j}$. Then $\bar{u}_{S,j}^\top F_S \bar{u}_{S,j} \ge \eta_j \lambda_j^\star$ and $0 \preceq \mathcal{K}_S \preceq \mathcal{K}$.
\end{proposition}

\begin{proof}
From $G_S v_j^\star = \sigma_j^\star P_S u_j^\star = \sqrt{\eta_j \lambda_j^\star}\,\bar{u}_{S,j}$ and Cauchy--Schwarz,
\[
  \sqrt{\eta_j \lambda_j^\star}
  = \langle G_S^\top \bar{u}_{S,j}, v_j^\star \rangle
  \le \|G_S^\top \bar{u}_{S,j}\|_2
  = \sqrt{\bar{u}_{S,j}^\top F_S \bar{u}_{S,j}};
\]
squaring both sides yields the lower bound. Moreover, $P_S^\top P_S \preceq I_d$ implies $\mathcal{K}_S = G^\top P_S^\top P_S G \preceq \mathcal{K}$.
\end{proof}

\begin{proposition}[Within-prompt subsampling expectation scaling and rank upper bound]
\label{prop:subsampling}
Drawing $K' \in \{2, \dots, K\}$ trajectories uniformly without replacement within each prompt of size $K$ and re-centering within each prompt produces a coarse operator satisfying
\[
  \E\big[F_{N_q \times K'}\big] = \frac{(K'-1)/K'}{(K-1)/K}\,F_{\mathrm{full}},
  \qquad
  \rank\big(F_{N_q \times K'}\big) \le N_q (K' - 1).
\]
\end{proposition}

\begin{proof}
For any single prompt $q$ and sampled subset $\mathcal{I}_q$ of size $K'$, the algebraic identity
\[
  \sum_{s \in \mathcal{I}_q} (g_{q,s} - \bar{g}_{q,\mathcal{I}_q})(g_{q,s} - \bar{g}_{q,\mathcal{I}_q})^\top
  = \frac{1}{2K'} \sum_{s \neq t \in \mathcal{I}_q} (g_{q,s} - g_{q,t})(g_{q,s} - g_{q,t})^\top
\]
and the joint inclusion probability $\frac{K'(K'-1)}{K(K-1)}$ of every ordered distinct pair $(s, t)$ immediately yield the scaling factor upon taking expectations under fixed prompt weights $w_q$. Within-prompt centering imposes one zero-sum constraint per prompt, bounding total rank by $N_q(K'-1)$.
\end{proof}

\begin{proposition}[Algebraic invariance of the Engram sparse hit-row support]
\label{prop:engram}
Engram 2/3-gram hash row indices are uniquely determined by the frozen corpus token IDs, and unhit rows have identically zero partial derivatives across all $N$ trajectories. Consequently, accumulating outer products over the sorted hit-row support $\Omega$ across mutually disjoint vocabulary shards and performing global reduction is algebraically identical in exact arithmetic to the Gram matrix and eigenvector projection of the full dense memory table.
\end{proposition}

%% file: sections/C_spectral_profile.tex
\section{Cross-Architecture Spectral Profiles and Stop-Gradient Decay}
\label{app:spectral}

\begin{enumerate}
  \item \textbf{Depth-wise Mode~1 energy distributions across five architectures:}
  \begin{itemize}
    \item \textbf{Qwen3-0.6B (dense, front-heavy):} Layer~2 alone carries 39.4\% of Mode~1 energy, driven by coherent residual-gradient accumulation in shallow layers.
    \item \textbf{Qwen3-8B (bimodal with mid-layer dead zone):} Shallow Layer~6 carries 41.5\%, whereas 19 consecutive middle layers (L16--L34) together account for only 0.11\%, with higher-mode energy rebounding into \texttt{lm\_head}.
    \item \textbf{Qwen3.5-35B-A3B (back-heavy inversion under GDN forget gates):} The first 12 layers retain only 10.5\%, while the back 28 layers concentrate 88.3\% (peaking at Layer~28 with 7.1\%).
    \item \textbf{DeepSeek-V4.0-Flash 284B (uniform full-depth under 4-stream mHC):} All 43 layers mix continuously with no low-energy dead zone, and routed experts still carry roughly 23.4\% of Mode~1 energy.
    \item \textbf{DeepSeek-V4.1-Flash 550B (single-pass mHC entry monopole):} Full-layer mHC parameters constitute only 0.007\% of the backbone yet hold 95.6\% of Mode~1 energy (with entry layers L0--L1 alone carrying 94.5\%). The 384E routed experts make up 98.5\% of the backbone but hold just 0.84\% of Mode~1 and 2.08\% of Mode~3 energy. Per-parameter curvature density spans $2.6\times 10^{10}\times$ between the highest- and lowest-density parameter families.
  \end{itemize}
  \item \textbf{Per-layer decay under routed-expert stop-gradient on 35B:} Holding forward activations strictly identical and cutting only routed-expert activation backpropagation degrades activation-gradient cosine relative to exact full backpropagation from 0.907 at Layer~39 to 0.428 at Layer~20 and 0.169 at Layer~0, while the concatenated dense weight-gradient vector cosine drops to 0.545.
\end{enumerate}

%% file: sections/D_runtime_details.tex
\section{System Runtime Implementation Details}
\label{app:runtime}

\subsection{Selective Mixed Precision and System Policy Configurations}
\label{app:sys_cfg}

Every execution entry point explicitly disables private internal formats as well as \texttt{HF32} for matrix multiplication and convolution during initialization, and pre-warms kernel compilation prior to worker launch to prevent multi-process \texttt{fork()} copy-on-write (CoW) bloat. Table~\ref{tab:sys_cfg} lists per-model sensitive-operator locking and runtime stacks.

\begin{table}[ht]
  \centering
  \caption{Selective mixed-precision and system runtime configurations across all five models.}
  \label{tab:sys_cfg}
  \footnotesize
  \setlength{\tabcolsep}{3.5pt}
  \begin{tabularx}{\linewidth}{@{}l >{\raggedright\arraybackslash}p{4.4cm} >{\raggedright\arraybackslash}X@{}}
    \toprule
    \textbf{Model} & \textbf{Precision \& FP32-Locked Operators} & \textbf{Core System Optimization Stack} \\
    \midrule
    \textbf{Qwen3-0.6B / 8B} &
    BF16 + FP32 accum.\ (\texttt{HF32} disabled) &
    End-to-end autograd-free runner + Ascend~C / bitwise-exact Triton fused backward + 1D Varlen packing (8B caches mid-layer dead-zone activations to skip recompute) \\
    \addlinespace[3pt]
    \textbf{Qwen3.5-35B-A3B} &
    FP32-locked routing \& GDN long-sequence recurrence + selective mixed precision &
    30-layer GDN full manual runner + bitwise-exact fused Triton kernels + Ascend~C fused linear kernels + \texttt{MAP\_PRIVATE} \\
    \addlinespace[3pt]
    \textbf{DeepSeek-V4.0-Flash} &
    FP32-locked routing + group-wise INT16 / dynamic-scale FP16 + BF16 outer products &
    32-NPU \texttt{DP=4$\times$EP=8} + four-tier storage + Ascend~C L2 fusion + five-track async pipeline + \texttt{MAP\_PRIVATE} + multi-threaded 3$\times$ NVMe \texttt{O\_DIRECT} \\
    \addlinespace[3pt]
    \textbf{DeepSeek-V4.1-Flash} &
    FP32-locked routing, Engram singular gating ($\sign(x)\sqrt{|x|+\varepsilon}$), \& CSA2 low-dim L2 norm + INT8/INT16/FP16 + BF16 outer products &
    Full 284B stack plus 430$\times$ Engram compaction, 40L HBM INT8 routing cache, explicit dual-slot ring pool, and dual-mode persistence (Full / Subset) \\
    \bottomrule
  \end{tabularx}
\end{table}
\FloatBarrier

\clearpage
\subsection{284B / 550B Runtime Mechanism Quick Reference}
\label{app:sys_mech}

Table~\ref{tab:sys_mech} summarizes the key runtime mechanisms, their target bottlenecks, and measured system impacts.

\begin{table}[ht]
  \centering
  \caption{Summary of key system runtime mechanisms, targeted bottlenecks, and measured impact.}
  \label{tab:sys_mech}
  \scriptsize
  \setlength{\tabcolsep}{3pt}
  \begin{tabularx}{\linewidth}{@{} >{\raggedright\arraybackslash}p{1.45cm} >{\raggedright\arraybackslash}p{3.85cm} >{\raggedright\arraybackslash}p{3.0cm} >{\raggedright\arraybackslash}X c @{}}
    \toprule
    \textbf{Category} & \textbf{Mechanism} & \textbf{Target Bottleneck / Stage} & \textbf{Measured Effect} & \textbf{Scale} \\
    \midrule
    \textbf{On-chip fusion} &
    Ascend~C 1~Cube : 2~Vector on-chip L2 dual-slot fused linear kernel (60 / 192~MB L2) &
    $m$-way outer-product intermediate \texttt{dW} HBM write amp.\ (Stage~4) &
    Eliminates $>$2.1~GB HBM traffic per microbatch on a 33.5M-param projection &
    284B / 550B \\
    \addlinespace[3pt]
    \textbf{On-chip fusion} &
    Bitwise-exact BiShengHIR Triton fused backward (norm, attn softmax, residual mix) &
    Fine-grained kernel launch overhead \& HBM reads/writes &
    1.7$\times$--2.1$\times$ kernel speedup with zero numerical drift &
    284B / 550B \\
    \addlinespace[3pt]
    \textbf{Packing \& reuse} &
    1D Varlen LPT minimax packing + valid-token-only routing &
    2D padding waste in MoE \& tail microbatch imbalance &
    0\% padding tokens enter routing; eliminates tail stragglers &
    284B / 550B \\
    \addlinespace[3pt]
    \textbf{Packing \& reuse} &
    Stage~1 zero-copy Engram compaction + 40L INT8 routing cache (reused in S2, dropped in S3) &
    Engram HBM footprint \& repeated search routing fwd/comm &
    Compresses each NPU's 394~GB Engram view to 873~MiB; eliminates 4 passes of routing comm &
    550B \\
    \addlinespace[3pt]
    \textbf{Tiering \& comm} &
    \texttt{/dev/shm} shared read-only dense weights + HBM-resident indices + group INT16 boundary acts + dyn-FP16 routed reduce &
    Redundant weight copies, activation RAM, \& cross-node DP bandwidth &
    Removes 8$\times$ dense replicas; halves activation RAM \& inter-node bandwidth (550B 40L routed reduce: 18.6~s) &
    284B / 550B \\
    \addlinespace[3pt]
    \textbf{Pipeline \& I/O} &
    Explicit dual-slot ring pool with non-blocking reclaim + 1D coalesced hierarchical \texttt{reduce\_scatter} + 24T OpenMP C++ 3$\times$ \texttt{O\_DIRECT} (Full) / online shard free (Subset) &
    Cross-stream HBM bloat, 100+ tiny \texttt{AllReduce}s, \& TB-scale write &
    Peak HBM locked at 49.5~GiB; Full writes 3.3~TB in 103.4~s; Subset saves $\sim$400~GB/node and writes in 1.94~s &
    284B / 550B \\
    \addlinespace[3pt]
    \textbf{OS memory gov.} &
    \texttt{MAP\_PRIVATE} $|$ \texttt{MAP\_ANONYMOUS} + pure-OS background \texttt{MADV\_DONTNEED} reclaim + disable THP + 8-NUMA bind + coalesced pinned slabs &
    \texttt{Shmem} retention causing \texttt{kcompactd} stalls, CoW bloat, \& remote NUMA penalty &
    Eliminates $>$500~GiB \texttt{Shmem} retention; node-available RAM stays $\ge$207~GiB throughout &
    284B / 550B \\
    \bottomrule
  \end{tabularx}
\end{table}
\FloatBarrier

%% file: sections/E_wallclock_scaling.tex
\section{Full Wall-Clock Runtimes and 550B Scaling Breakdown}
\label{app:wallclock}

Table~\ref{tab:wallclock} reports both warm-core end-to-end solve time (main-table convention) and complete wall-clock runtime including one-time environment initialization and kernel compilation across all evaluated scales and output modes.

\begin{table}[ht]
  \centering
  \caption{Warm-core end-to-end solve times, full wall-clock runtimes (including initialization), and peak per-NPU HBM across all five models.}
  \label{tab:wallclock}
  \footnotesize
  \setlength{\tabcolsep}{4.5pt}
  \resizebox{\linewidth}{!}{%
  \begin{tabular}{@{}l c c c c@{}}
    \toprule
    \textbf{Model \& Output Mode} & \textbf{NPUs} & \textbf{Warm-Core Solve (min)} & \textbf{Full Wall-Clock w/ Init (min)} & \textbf{Peak HBM (GiB)} \\
    \midrule
    \textbf{Qwen3-0.6B} Full & 8 & 1.48 & 1.67 & 26.0 \\
    \textbf{Qwen3-8B} Full & 8 & 3.90 & 4.20 & 58.5 \\
    \textbf{Qwen3.5-35B-A3B} Full \scriptsize\textit{(1-NVMe)} & 8 & 11.6 \scriptsize(693.5~s) & 11.7 \scriptsize(699.0~s) & 52.9 \\
    \textbf{DeepSeek-V4.0-Flash} Full & 32 & 7.85 & 8.28 & 37.3 \\
    \textbf{DeepSeek-V4.1-Flash} Full & 32 & 18.1 \scriptsize(1,085.3~s) & 19.4 \scriptsize(1,162.6~s) & 49.5 \\
    \textbf{DeepSeek-V4.1-Flash} Subset & 32 & 17.2 \scriptsize(1,032.0~s) & 19.1 \scriptsize(1,145.2~s) & 49.0 \\
    \textbf{DeepSeek-V4.1-Flash} Full & 64 & 14.0 \scriptsize(842.8~s) & 15.1 & 45.2 \\
    \bottomrule
  \end{tabular}%
  }
\end{table}

\begin{itemize}
  \item \textbf{32 $\to$ 64~NPU replication-wall breakdown (550B, fixed \texttt{EP=8}):} Stage~1 local NVMe cold-weight reads remain an incompressible floor of roughly 195~s per node; cross-node synchronization barrier wait increases from 15.4~s (4 nodes) to 41.1~s (8 nodes); cross-node routed-expert reduction rises from 18.6~s to 44.3~s. At 64~NPUs, Full and Subset disk writes take 74.5~s and 1.29~s, respectively (57.9$\times$).
  \item \textbf{Optional auxiliary stages (550B):} Enabling independent pure-FP32 raw-operator posterior verification brings 32-NPU full wall-clock time (with initialization) to 36.8~min ($\sim$1,000~s for verification). Offline estimation of 85th-percentile prompt weights on a brand-new corpus takes 21.2~min on 16~NPUs ($\sim$10~min equivalent on 32~NPUs) and is reused across all subsequent solves on that corpus.
\end{itemize}

%% file: sections/F_fidelity_details.tex
\clearpage
\section{550B Full 748.8B-Parameter Eight-Group FP64 Fidelity Details}
\label{app:fidelity}

Table~\ref{tab:fidelity_8grp} reports the complete eight-group distributed FP64 principal-angle cosines comparing the 32-NPU 550B FisherAcc Full output (18.1~min) against the 112.5~min synchronous reference implementation. Each parameter group is independently re-orthogonalized in FP64 prior to computing singular values.

\begin{table}[h]
  \centering
  \caption{Distributed FP64 principal-angle cosines of 32-NPU 550B FisherAcc Full output against the 112.5~min synchronous reference across all eight parameter groups (each independently re-orthogonalized).}
  \label{tab:fidelity_8grp}
  \small
  \begin{tabular}{@{}l c c c@{}}
    \toprule
    \textbf{Parameter Group} & $\cos\theta_1$ (best) & $\cos\theta_2$ & $\cos\theta_3$ (worst) \\
    \midrule
    \textbf{Entire Model (all 748.8B)} & \textbf{0.999920} & \textbf{0.999756} & \textbf{0.999448} \\
    \textbf{Dense Core} & 0.999934 & 0.999797 & 0.999517 \\
    \textbf{Layers 0--7 (shallow)} & 0.999993 & 0.999981 & 0.999922 \\
    \textbf{Layers 8--39 (deep)} & 0.998595 & 0.996300 & 0.995919 \\
    \textbf{Routed Experts (384E)} & 0.998703 & 0.997041 & 0.995943 \\
    \textbf{Engram Tables (197B)} & 0.999203 & 0.997932 & 0.997733 \\
    \textbf{Output Head (\texttt{lm\_head})} & 0.999106 & 0.997757 & 0.995762 \\
    \textbf{Embeddings} & 0.999316 & 0.998543 & 0.997413 \\
    \bottomrule
  \end{tabular}
\end{table}
\FloatBarrier

In independent posterior pure-FP32 raw-operator verification, the projected $3\times 3$ matrix $H = (G^\top \hat{U}_3)^\top (G^\top \hat{U}_3)$ has eigenvalues $44{,}211.9$, $24{,}394.0$, and $20{,}604.6$, summing to a 3-mode trace of $89{,}211$ (slightly exceeding the synchronous reference trace of $89{,}046$), with all internal rotation-matrix diagonal entries $|\diag(P_{\mathrm{rot}})| \ge 0.99999$.

%% file: sections/G_stratedit.tex
\section{Downstream \StratEdit{} Solver Replacement Validation}
\label{app:stratedit}

Under a unified forward $\mathrm{KL} = 0.05$~nats/tok budget (all three arms freeze Engram and cap entry mHC at 0.15; Reference and Full allow routed-expert edits whereas Subset freezes routing), we substitute 550B FisherAcc outputs directly for the 112.5~min synchronous reference inside \StratEdit{} \citep{lin2026stratedit}. Table~\ref{tab:stratedit} reports paired evaluation results across four reasoning and instruction-following benchmarks.

\begin{table}[ht]
  \centering
  \caption{550B four-benchmark solver replacement results inside \StratEdit{} (AIME24 sampled $4\times$/prompt; others $1\times$/prompt).}
  \label{tab:stratedit}
  \footnotesize
  \setlength{\tabcolsep}{4pt}
  \resizebox{\linewidth}{!}{%
  \begin{tabular}{@{}l c c c c c@{}}
    \toprule
    \textbf{Benchmark} & \textbf{Prompts} & \textbf{Paired Samples} & \textbf{Reference (112.5m)} & \textbf{FisherAcc Full} & \textbf{FisherAcc Subset} \\
    \midrule
    \textbf{AIME24} & 30 & 120 & 93.33\% & 94.17\% & \textbf{96.67\%} \\
    \textbf{GPQA-Diamond} \citep{rein2024gpqa} & 198 & 198 & 79.29\% & 78.79\% & 79.29\% \\
    \textbf{HumanEval+} \citep{liu2023evalplus} & 164 & 164 & 90.85\% & 87.20\% & \textbf{91.46\%} \\
    \textbf{IFEval} \citep{zhou2023ifeval} & 541 & 541 & 88.72\% & 87.99\% & 88.72\% \\
    \midrule
    \textbf{Aggregate Accuracy} & \textbf{933} & \textbf{1,023} & \textbf{87.78\%} & \textbf{86.80\%} & \textbf{88.27\%} \\
    \scriptsize\textit{(Length $\Delta$ vs.\ base / Policy KL vs.\ Ref.)} & & & \scriptsize\textit{($-$7.2\% / ---)} & \scriptsize\textit{($-$5.4\% / 0.0020)} & \scriptsize\textit{($-$7.9\% / 0.0048)} \\
    \bottomrule
  \end{tabular}%
  }
\end{table}

Using 933-prompt equal-weight bootstrap (10,000 resamples) and prompt-level paired permutation tests, the 95\% confidence intervals relative to Reference are $[-2.73, +0.38]$~pp ($p=0.173$) for Full and $[-1.26, +1.63]$~pp ($p=0.795$) for Subset, confirming no statistically significant accuracy difference. Full evaluation and deployment details of \StratEdit{} on 284B and 550B models are presented in the companion application paper \citep{lin2026stratedit}.